\PassOptionsToPackage{dvipsnames,table}{xcolor}
\documentclass[]{style}

\usepackage{amsmath,amssymb,amsthm}
\usepackage{tabularx,array}
\usepackage{adjustbox}
\usepackage{caption}
\usepackage{xcolor}
\usepackage{tikz}
\usepackage{float}
\usepackage{placeins}
\usepackage{wrapfig}
\usepackage{needspace}
\usepackage{afterpage}
\usepackage{xurl}
\usepackage{natbib}
\usepackage{wrapfig}
\usepackage{booktabs}
\usepackage{amsmath,amssymb}
\usepackage{algorithm}
\usepackage{algorithmic}
\usepackage{booktabs}
\usepackage{enumitem}
\usepackage{hyperref}
\usepackage{url}
\usepackage{amsmath}
\DeclareMathOperator*{\argmax}{arg\,max}

\usepackage{graphicx}   
\usepackage{xcolor}
\usepackage{multirow}
\usepackage{booktabs}
\usepackage{colortbl}
\usepackage{amsmath,booktabs,tabularx,array}
\usepackage{mathtools}
\usepackage{wrapfig}
\usepackage{float}
\definecolor{closedrow}{RGB}{245, 241, 250}   
\definecolor{openrow}{RGB}{238, 247, 253}     
\definecolor{rsrow}{RGB}{240, 249, 240}       
\definecolor{oursrow}{RGB}{255, 245, 214}     
\definecolor{headertext}{RGB}{110, 110, 110}  

\usepackage{amsmath}
\usepackage{xcolor}
\usepackage{fvextra}

\definecolor{paperblue}{RGB}{0,65,190}

\DefineVerbatimEnvironment{promptbox}{Verbatim}{
    fontsize=\small,
    breaklines=true,
    breakanywhere=true,
    breaksymbolleft={},
    breaksymbolright={},
    frame=single,
    framerule=0.4pt,
    framesep=2mm,
    rulecolor=\color{paperblue!40},
    formatcom=\color{paperblue}
}

\setcitestyle{numbers,square,sort&compress,citesep={,}}

\newcolumntype{R}{>{\raggedleft\arraybackslash}X}

\newcolumntype{Y}{>{\raggedright\arraybackslash}X}
\title{TerraEvo: Skill-Guided Self-Evolution of Earth Observation Vision-Language Models}

\author[1]{{Mustansar Fiaz}}
\author[1]{{Hiyam Debary}}
\author[1]{{Paolo Fraccaro}}
\author[2]{{Danda Pani Paudel}}
\author[3,4]{{\\ Fahad Shahbaz Khan}}
\author[3,5]{{Salman Khan}}
\affiliation[1]{IBM Research}
\affiliation[2]{INSAIT}
\affiliation[3]{Mohamed bin Zayed University of Artificial Intelligence}
\affiliation[4]{Linköping University}
\affiliation[5]{Australian National University}

\abstract{
Remote-sensing vision-language models (VLMs) remain heavily dependent on human-annotated supervision, constraining their scalability across increasingly diverse Earth observation (EO) imagery. 
Self-evolution offers a promising alternative, yet sustaining the reliability and diversity of self-generated supervision remains challenging. We introduce \textbf{TerraEvo}, a self-evolving framework that enables Proposer and Solver roles to co-evolve from unlabeled EO imagery without additional human annotations or an external judge. At its core, skill-guided Socratic dialogue transforms the Solver's answer disagreement into targeted follow-up questions. 
{Quality supervision and adaptive rewards encourage valid, visually grounded questions, while skill balancing, regularization, and replay support learning across diverse EO tasks.}
A composite label-free learning signal further integrates answer consistency and reasoning quality to guide Solver improvement. 
Across five remote-sensing benchmarks, TerraEvo achieves the highest average accuracy among the evaluated general-purpose and domain-specific models, while ablation studies demonstrate the effectiveness of its key components. 
}

\newcommand{\websiteicon}{\tikz[baseline=-0.6ex, line width=0.7pt, metablue]{%
  \draw (0,0) circle (0.6em); \draw (0,0) ellipse (0.26em and 0.6em);
  \draw (-0.6em,0) -- (0.6em,0); \draw (-0.52em,0.3em) -- (0.52em,0.3em); \draw (-0.52em,-0.3em) -- (0.52em,-0.3em);}}
\resource{\websiteicon}{Project Page}{https://mustansarfiaz.github.io/TerraEvo/}

\makeatletter
\renewcommand{\resourceicon}[1]{#1}
\renewcommand{\printresources}{%
  \ifdefempty{\resourcelist}{}{%
    \vskip 10pt
    {\small
      \setlength{\tabcolsep}{5pt}%
      \renewcommand{\arraystretch}{1.0}%
      \begin{tabularx}{\linewidth}{@{}c>{\raggedright\arraybackslash}l>{\raggedright\arraybackslash}X@{}}
        \resourcelist
      \end{tabularx}%
    }%
    \vskip 2pt
  }%
}
\makeatother

\begin{document}

\maketitle
\vspace{-0.5em}
\begin{figure}[H]
    \centering
    \resizebox{\textwidth}{!}{%
        \includegraphics[width=1.0\linewidth]{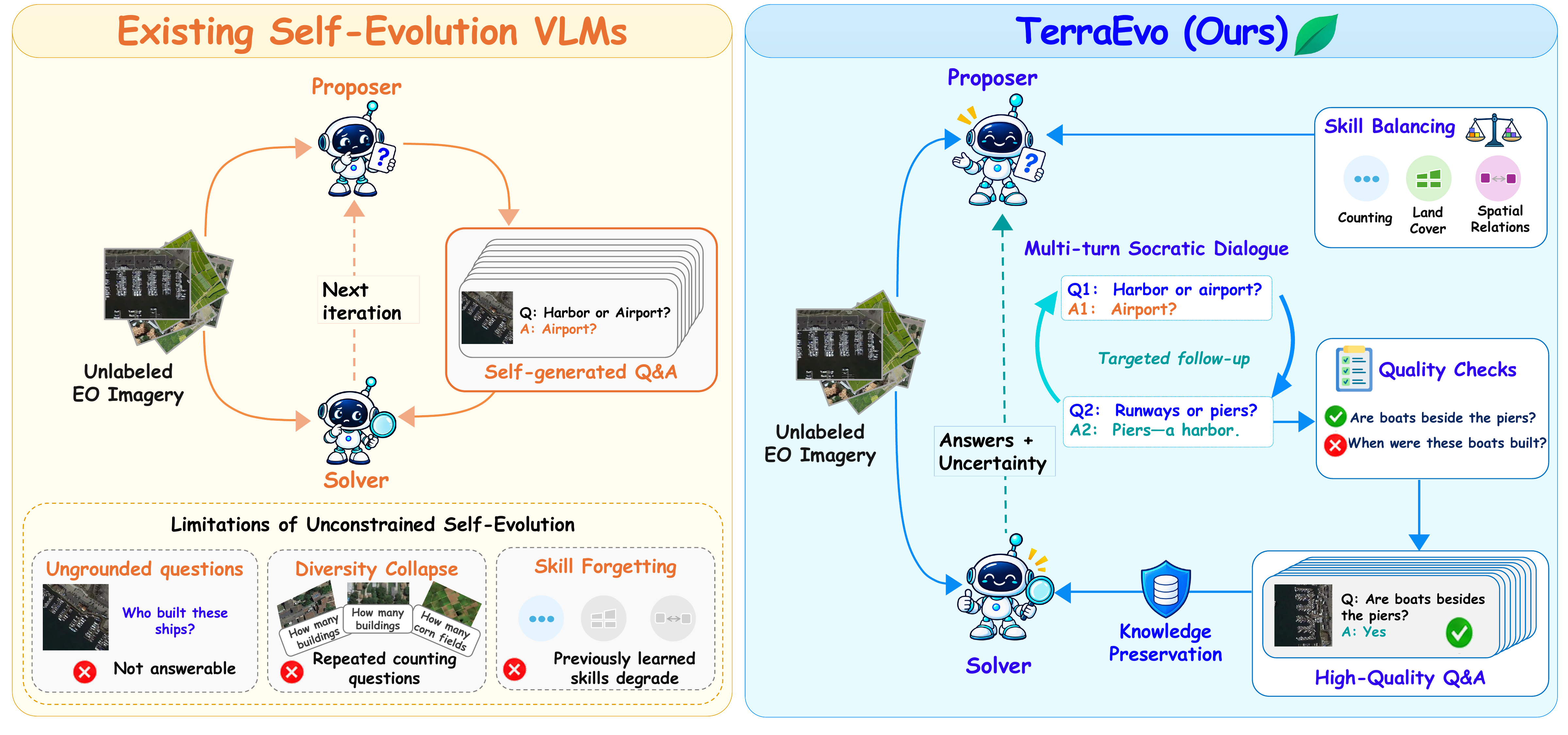} 
    }
    \caption{\textbf{Comparison of existing self-evolving VLMs and TerraEvo.}Unconstrained self-evolution risks ungrounded questions, limited skill diversity, and skill forgetting. TerraEvo combines Socratic dialogue, skill balancing, quality supervision, and knowledge preservation to support reliable self-evolution from unlabeled EO imagery.}
    \label{fig:intro_fig}
\end{figure}


\clearpage

\section{Introduction}

Interpreting complex scenes from high-resolution satellite and aerial imagery is a key challenge in remote sensing, with important applications in change detection, land-use classification, urban planning, environmental monitoring, and disaster response~\citep{fiaz2025hyret, danish2026terrafm, soni2025earthdial,gupta2019xbd}.
As the volume of EO imagery grows, models must understand how objects and their surroundings relate to one another. For example, answering \textit{``Which buildings are cut off from the main road by floodwater?''} requires identifying buildings, tracing their access roads, and determining where floodwater interrupts these connections. Recognizing objects alone is insufficient to answer such questions, which depend on spatial relationships and scene conditions.
Recent EO vision-language models (VLMs) have made progress in multimodal understanding and reasoning~\citep{kuckreja2024geochat,fiaz2025geovlm,liu2026zoomearth,wang2026geollava}, with improved performance on visual reasoning benchmarks~\citep{wang2026geoeyes,yao2026remotereasoner}. However, these advances rely heavily on human-labeled training data, limiting their scalability across diverse EO tasks and scenes. Although EO imagery is increasingly available, high-quality annotated data remain scarce, especially data that jointly connect images, questions, and answers for reasoning-intensive tasks. This gap motivates our central research question. \textit{``Can VLMs progressively improve their capabilities using self-generated learning signals from unlabeled Earth observation (EO) imagery?''}

Self-evolution in Large Language Models (LLMs)  has emerged as a popular mechanism that enables models to generate training signals through self-play~\citep{liu2025breaking} and self-critique~\citep{wu2025meta}.
Several approaches organize learning as a closed loop between the proposal and the solver roles~\citep{huang2026r,zhao2026absolute,yang2026spell}, allowing self-driven improvement without additional human annotation.
Recent work extends this approach to VLMs, enabling them to advance through self-generated learning signals, such as \citep{he2026visplay, li2026mm}. However, reliance on self-consistency can reinforce incorrect predictions when agreement is treated as evidence of correctness \citep{thawakar2025evolmm, he2026visplay, sunil2026ireasoner}.

Generating reliable supervision from images introduces a fundamental vulnerability, as errors in visual understanding can affect both question generation and answering. Without appropriate quality and diversity controls, self-evolving training may produce repetitive, poorly grounded questions and gradually concentrate on a narrow set of easy skills.
These vulnerabilities are particularly challenging in EO imagery, where scenes contain densely packed small objects, complex spatial relationships, seasonal and illumination changes, and limited coverage of rare events in the scenes.
As a result, unconstrained self-evolution may favor shallow, low-diversity questions that fail to capture the range of skills required for EO understanding, as illustrated in Fig. \ref{fig:intro_fig}. 
Although answer agreement provides a useful learning signal, it does not by itself ensure visual grounding, sound reasoning, or balanced skill coverage  \citep{thawakar2025evolmm, he2026visplay}. These limitations motivate a Proposer–Solver framework that strengthens the reliability of self-generated supervision while maintaining question quality and skill diversity.

To address these challenges, we introduce TerraEvo, a self-evolving framework that co-evolves Proposer and Solver roles from unlabeled EO imagery without additional human annotations or an external judge.
The proposed framework enables their interaction such that each interaction targets an under-represented skill and follows a multi-turn Socratic dialogue, where the Proposer conditions subsequent questions on disagreement among the Solver’s sampled answers. An adaptive question reward calibrates question difficulty using the Solver’s answer agreement while accounting for skill coverage, validity, and repetition. The highest-reward question across the dialogue is selected for training.
TerraEvo combines quality supervision and skill balancing to improve reliability and diversity of self-generated questions. A sliding-window skill tracker guides question generation through an under-representation bonus and targeted regeneration. A content-based router checks skill assignments, while the Solver assesses question grounding, answerability, and validity. The Solver learns through a composite reward that combines soft answer agreement, trajectory-level agreement, and CoT quality. Skill-adaptive KL regularization limits policy drift, while skill-balanced replay maintains exposure to previously encountered skills. Per-skill confidence thresholds and validity checks govern admission to the replay buffer. Our main contributions are summarized below.

\begin{itemize}
    \item We introduce TerraEvo, a self-evolving framework for EO VLMs that combines skill-targeted Socratic dialogue with adaptive question rewards. Follow-ups use the Solver’s answer disagreement to refine questions, and training selects the highest-reward question across the dialogue.

    \item We develop quality and diversity controls that combine content-based skill verification, question-validity checks, and skill-aware generation to mitigate poorly grounded questions and narrow skill coverage.
    

    \item {We combine answer agreement, trajectory agreement, and CoT quality in a label-free Solver reward, complemented by skill-adaptive KL regularization and skill-balanced replay intended to support retention.}

\end{itemize}

\section{Related Work}
\label{sec:related_work}

\subsection{Earth Observation Vision-Language Models}
Advances in general-purpose vision-language models (VLMs) \citep{bai2025qwen2,bai2025qwen3,zhu2025internvl3,chen2024internvl} have catalyzed their rapid adaptation to satellite and aerial imagery, enabling natural-language interaction with Earth observation (EO) data. GeoChat \citep{kuckreja2024geochat} and EarthGPT \citep{zhang2024earthgpt} support geospatial dialogue capabilities across diverse tasks, extending interaction with overhead imagery beyond fixed, task-specific outputs. Building on this foundation, VHM \citep{pang2025vhm}, GeoLLaVA-8K \citep{wang2026geollava}, EarthDial \citep{soni2025earthdial}, TEOChat \citep{irvin2025teochat}, SkySenseGPT \citep{luo2024skysensegpt}, and LHRS-Bot \citep{muhtar2024lhrs} further expanded the capabilities and task coverage of EO VLMs.
More recently, Geo-R1 \citep{zhang2026geo}, GeoVLM-R1 \citep{fiaz2025geovlm}, and RSThinker \citep{liu2026towards} have explored reinforcement fine-tuning and explicit reasoning to improve performance on EO tasks.
Despite these advances, constructing suitable training data and supervision remains a major challenge as EO imagery grows in volume and geographic coverage. 

\subsection{Self-Evolving Vision-Language Models}

Self-evolution enables large language models to improve through self-generated training data and feedback, reducing reliance on additional human annotation \citep{liu2025breaking,zhao2026absolute,wu2025meta,yang2026spell}. Several VLM frameworks extend this idea through interacting question-generation and answer-generation roles. EvoLMM \citep{thawakar2025evolmm} jointly evolves question generation and answering using continuous self-consistency rewards.  {iReasoner \citep{sunil2026ireasoner} adds agreement between reasoning trajectories to answer agreement. VisPlay \citep{he2026visplay} combines uncertainty-based question rewards with diversity regularization in an image-conditioned Questioner–Reasoner framework.} 
C2-Evo \citep{chen2025c2} jointly evolves multimodal training data and model capabilities through adaptive data generation and selection. DoGe \citep{li2026decouple} separates context understanding from problem solving through Thinker and Solver components. Vision-Zero~\citep{wang2026vision} introduces dependencies on external tools, such as the image-editing modules used.  DUEL \citep{qiu2026duel} uses adversarial self-play between a Challenger that generates paired claims and a Solver that verifies them against the image.

\textbf{Limitations.} These approaches address complementary aspects of self-evolution, but answer agreement alone cannot establish visual correctness or ensure skill coverage. In EO imagery, self-generated questions may be poorly grounded or favor familiar tasks, leaving other skills under-represented, and continued training on such skewed data can erode prior knowledge. TerraEvo addresses these challenges through skill-targeted, Solver-conditioned multi-turn dialogue, content-based skill verification, question-validity checks, and composite label-free rewards, while skill-adaptive KL regularization and skill-balanced replay preserve knowledge across skills.

\begin{figure*}[t!]
\centering
 \includegraphics[width=1.0\linewidth]{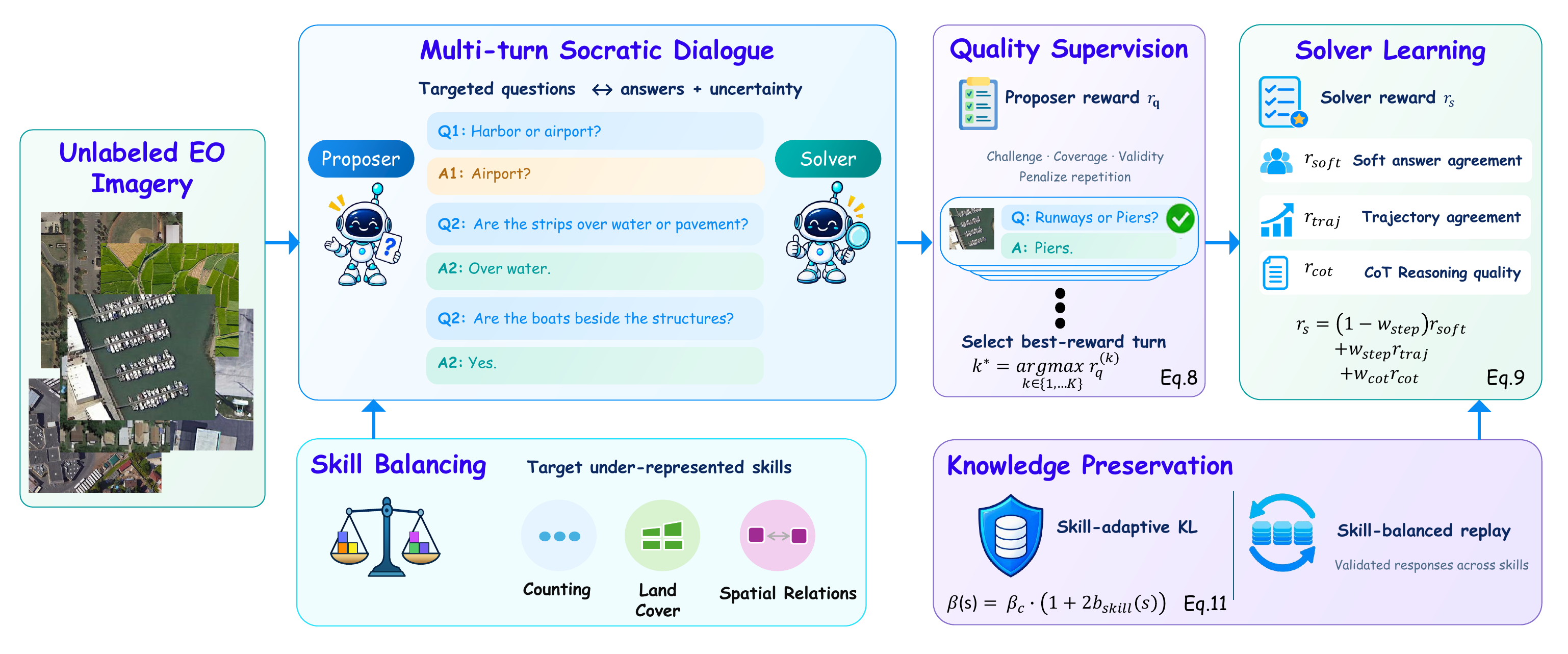} 
\caption{\textbf{Overview of TerraEvo.} A skill-guided Proposer generates questions through Solver-conditioned Socratic dialogue on unlabeled EO imagery. The Proposer reward $r_q$ favors challenging, diverse, and valid questions, and the turn with the highest reward is selected for training and periodic Proposer updates (Eq.~\ref{eq:bestturn}). The Solver is trained with a composite reward $r_s$ that combines answer agreement, trajectory agreement, and reasoning quality (Eq.~\ref{eq:compositereward}). Skill-adaptive KL  $\beta(s)$ (Eq.~\ref{eq:klbeta}) and skill-balanced replay support knowledge preservation.}
 \label{fig:main_framework}
\end{figure*}

\section{Preliminaries}
\label{sec:prelim}

Let a Proposer $\pi_q$ generate a question $q$ for an image input $x$, and a Solver $\pi_s$ produce a response $o$ given context $c=(x,q)$. Each role learns from its own scalar reward and is regularized toward a reference policy $\pi_\text{ref}$.

\textbf{Solver learning.} The Solver $\pi_s$ uses a Group Relative Policy Optimization (GRPO)-based update that compares rewards across responses to the same context. For a group of $G>1$ responses $\{o_j\}_{j=1}^{G}$ with rewards $\{r_j\}_{j=1}^{G}$, the normalized advantage is
\begin{equation}
    \hat A_j = \frac{r_j-\mu_r}{\sigma_r+\varepsilon},
  \label{eq:advantage}
\end{equation}
where $\mu_r$ and $\sigma_r$ denote the group reward mean and standard deviation, and $\varepsilon=10^{-8}$ ensures numerical stability.
The advantage-weighted objective combines learning with reference-policy regularization.
\begin{equation}
  \mathcal{L}_\text{Solver}(\theta_s)
  = -\frac{1}{G}\sum_{j=1}^{G}
  \hat A_j\,\overline{\log\pi_{\theta_s}(o_j\mid c)}
  + \beta_s\,\overline{D_\text{KL}}
(\pi_{\theta_s}\Vert\pi_\text{ref}),
  \label{eq:solver_loss}
\end{equation}
where the overline denotes token averaging to normalize for response length, and $\beta_s$ balances reward-driven learning with regularization toward the reference policy to limit policy drift.

\textbf{Proposer learning.} The Proposer $\pi_q$ is optimized using REINFORCE with reward $r_q$ for a generated output $o_q$. A moving-average baseline $b$ centers the reward to obtain the advantage $r_q-b$. The objective combines reward-weighted learning with reference-policy regularization:
\begin{equation}
  \mathcal{L}_\text{Proposer}(\theta_q)
  = (r_q-b)\cdot\mathrm{CE}(\theta_q)
  + \beta_p\,D_\text{KL}(\pi_{\theta_q}\Vert\pi_\text{ref}),
  \qquad b\leftarrow m_b b+(1-m_b)r_q,
  \label{eq:reinforce}
\end{equation}
where $\mathrm{CE}(\theta_q)$ is the token-averaged negative log-likelihood of the generated output given its input context. The coefficient $m_b$ controls baseline smoothing, while $\beta_p$ balances reward-driven learning with regularization toward the reference policy.

\section{Method}
\label{sec:method}

We introduce TerraEvo, a self-evolving framework that improves EO vision-language models through self-generated supervision from unlabeled imagery, without additional human annotations or an external judge. As illustrated in Fig.~\ref{fig:main_framework}, a \textit{Proposer} ($\pi_q$) and a \textit{Solver} ($\pi_s$) share a VLM backbone with separate LoRA adapters. Skill balancing directs the Proposer toward under-represented skills, while multi-turn Socratic dialogue conditions follow-up questions on the Solver's answer disagreement. Quality supervision assesses question validity, and an adaptive Proposer reward guides selection of the highest-reward question and Proposer learning. The Solver learns from its sampled responses through a composite reward that combines answer agreement, trajectory agreement, and chain-of-thought (CoT) reasoning quality. Skill-adaptive regularization and balanced replay complement these updates while helping preserve knowledge across skills.

\subsection{Skill Balancing}
\label{sec:tracker}

Unconstrained question generation may favor familiar tasks, leaving other skills under-represented. TerraEvo promotes coverage across eight skill categories $\mathcal{S}$ comprising counting, classification, spatial, assessment, attributes, temporal, reasoning, and scene. A skill tracker monitors recent question counts for each skill and guides the Proposer toward under-represented categories.

\textbf{Skill bonus.} 
The tracker maintains a sliding window of the $W$ most recently resolved skill labels, including those of questions that fail the validity check. Let $n_s$ denote the count for skill $s$ and $\bar n=\tfrac{1}{|\mathcal S|}\sum_{s'}n_{s'}$ the mean count across skills. The skill bonus is
\begin{equation}
  b_\text{skill}(s)=\max\!\left(\frac{\bar n-n_s}{\bar n},0\right),
  \label{eq:skillbonus}
\end{equation}
which assigns larger bonuses to skills with lower representation. The bonus is initialized to one for every skill when the tracking window is empty.

\textbf{Targeted generation and hard-forcing.} For each dialogue, we select $s^\text{tgt}=\argmax_s b_\text{skill}(s)$ as the target skill. When its bonus exceeds $\tau_\text{force}=0.40$, we activate hard-forcing through a target-skill instruction and up to $R_\text{max}=3$ generation attempts per turn. The first question whose resolved label matches the target is retained, or the final attempt if none matches. After at least 50 observations, a diversity hint also discourages skills with counts above $1.6\bar n$, except for the current target.

\subsection{Multi-Turn Socratic Interaction}
\label{sec:socratic}

A single question offers limited scope for addressing the Solver's uncertainty. Given the target skill $s^\text{tgt}$ selected in Section~\ref{sec:tracker}, TerraEvo runs up to $K_\text{max}$ dialogue turns for each image record $x$. At turn $k$, the Solver samples $M$ responses to question $q_k$. Their normalized answers define the empirical distribution $p(a\mid x,q_k)$, where each probability is the fraction of samples producing answer $a$.
The majority answer is $\hat a_k=\argmax_a p(a\mid x,q_k)$, and its agreement score is $u_k=u(x,q_k)=\max_a p(a\mid x,q_k)$.
The dialogue ends when $u_k\geq\tau_\text{stop}$ or after $K_\text{max}$ turns. Otherwise, the Proposer receives a feedback summary $f_k$ highlighting disagreement between the majority answer and minority answers from turn $k$. This feedback guides a targeted follow-up that asks the Solver to distinguish between the competing answers:
\begin{equation}
    q_{k+1}\sim\pi_q(\cdot\mid x,s^\text{tgt},f_k),
  \qquad k<K_\text{max}.
  \label{eq:followup}
\end{equation}
The target skill and the regeneration decision established in Section~\ref{sec:tracker} remain fixed throughout the dialogue. Answer agreement serves as a proxy for the Solver's uncertainty but does not guarantee correctness.

\subsection{Quality Supervision and Proposer Reward}
\label{sec:quality}

Reliable self-generated supervision requires visually grounded questions and accurate skill assignments. Complementing skill balancing (Section~\ref{sec:tracker}), a quality supervisor assesses question validity and skill consistency. These assessments contribute to the Proposer reward used to select the best question across dialogue turns (Section~\ref{sec:preward}).

\subsubsection{Quality Supervisor}
\label{sec:router}

The quality supervisor checks both the skill represented by a question and whether it supports useful visual supervision. Since the skill assigned to a question determines its skill bonus, accepting the Proposer's declared tag without verification could reward incorrect assignments. A keyword-based router therefore checks the tag against the question's content.
For example, ``How many buildings are surrounded by floodwater?'' combines a disaster-related context with a counting task, which may lead the Proposer to assign an \textit{assessment} tag. The router prioritizes the cue ``how many'' and resolves the primary skill as \textit{counting}, because the requested answer is a quantity rather than a judgment of flood severity.
If no category matches, the router retains a declared tag from the supported taxonomy or defaults to \textit{scene}. The resolved label guides skill tracking, skill-bonus computation, and replay assignment, reducing the risk of counting a question toward the wrong skill.

Skill verification is followed by question validation to assess whether the proposed task is supported by the image. Given the image, question, and resolved skill $\hat s$, the Solver jointly evaluates visual grounding, semantic validity, answerability from the image alone, and consistency with the assigned skill. This assessment produces a binary signal $\rho(x,q,\hat s)\in\{0,1\}$ that contributes to the Proposer reward. For questions that pass validation and the skill-specific confidence gate (Section~\ref{sec:preservation}), a separate Solver query checks whether the majority answer is supported by the image. The answer-verification check governs replay admission but does not contribute to the Proposer reward. Separating these checks is important because a valid question may still receive an incorrect majority answer. During the first $S_\text{warm}=200$ steps, both checks are bypassed to support initial training. 
{After warmup, a response enters the replay buffer only if it passes question validation, answer verification, and the skill-specific agreement gate. A question that fails validation loses the Proposer's validity bonus and cannot enter replay, but it is still used in the regular Solver update. These checks need no human labels or external judge. They use the Solver itself, so they can share its visual errors and do not guarantee correctness.}

\subsubsection{Proposer Reward}
\label{sec:preward}

The question reward encourages appropriate difficulty, broader skill coverage, and validity:
\begin{equation}
  r_q(x,q,\hat s) = \min\!\Bigl(1,\; r_\text{diff}(x,q) + \lambda\,b_\text{skill}(\hat s) + \lambda\,\rho(x,q,\hat s)\Bigr),
  \label{eq:proposerreward}
\end{equation}
where $\rho(x,q,\hat s)$ is the validity signal and $\lambda$ weights both the skill and validity bonuses. The difficulty term calibrates question difficulty using the Solver's recent answer agreement. It rewards agreement below an adaptive reference, favors answer entropy near a target level, and penalizes repeated questions:
\begin{equation}
    r_\text{diff}(x,q) = \text{clip}\!\Bigl(\alpha_d\,\text{clip}\bigl(\tfrac{\tau_\text{ref}-u(x,q)}{\tau_\text{ref}},0,1\bigr) + \alpha_e\,e^{-\frac{(H(x,q)-\mu_H)^2}{2\sigma_H^2}} - \alpha_b\,P_\text{BLEU}(q),\,0,\,1\Bigr),
  \label{eq:emareward}
\end{equation}
where $\tau_\text{ref}=\min(1,\bar e+\delta)$ is the adaptive agreement reference, with $\delta$ denoting the agreement margin. Here, $\bar e$ is an exponential moving average of answer agreement with smoothing coefficient $m_e$, updated as $\bar e\leftarrow m_e\bar e+(1-m_e)u(x,q)$ before scoring. The entropy $H(x,q)$ measures variation in sampled answers, and $P_\text{BLEU}(q)$ discourages repetition within the dialogue. The difficulty reward is bounded in $[0,1]$ and contributes to the Proposer reward used for question selection and policy updates.
For each of the $K$ completed turns, where $K\leq K_\text{max}$, let $\hat s_k$ be the resolved skill of question $q_k$, and $r_q^{(k)} = r_q(x, q_k, \hat s_k)$ be its Proposer reward. We then select the question with the highest reward
\begin{equation}
k^\star = \argmax_{k\in\{1,\dots,K\}} r_q^{(k)}, \qquad q^\star = q_{k^\star}.
\label{eq:bestturn}
\end{equation}
The selected question may come from any completed turn, and its existing Solver responses are reused for training.

\subsection{Solver Learning and Knowledge Preservation}
\label{sec:learning}

\subsubsection{Composite Solver Reward}
\label{sec:reward}

For the selected question $q^\star$, we evaluate each sampled response using a composite label-free reward that combines soft answer agreement ($r_\text{soft}$), trajectory agreement ($r_\text{traj}$), and chain-of-thought quality ($r_\text{cot}$):
\begin{equation}
  r_s^{(j)} = (1-w_\text{step}(t))\,r_\text{soft}^{(j)} + w_\text{step}(t)\,r_\text{traj}^{(j)} + w_\text{cot}(t)\,r_\text{cot}^{(j)},
  \label{eq:compositereward}
\end{equation}
where $w_\text{step}(t)$ and $w_\text{cot}(t)$ gradually increase the contribution of trajectory agreement and CoT quality after warmup. Responses are ranked by their composite rewards, and the highest-reward half are retained for Solver learning. The resulting group of $G=M-\lfloor M/2\rfloor$ responses receives one gradient update using the advantages defined in Eq.~\ref{eq:advantage} and the objective in Eq.~\ref{eq:solver_loss}.

\textbf{Soft answer agreement.} We assign each response a continuous reward based on how frequently its answer appears among the $M$ samples:
$r_\text{soft}^{(j)} = p(a_j\mid x,q^\star)^\gamma
\bigl(1-w_\ell\,\text{clip}(\tfrac{\ell_j-L_\text{tgt}}{L_\text{tgt}},0,1)\bigr)$,
where $a_j$ is the answer produced by response $j$ and $p(a_j\mid x,q^\star)$ is the fraction of sampled responses producing answer $a_j$, while $\gamma$ controls the emphasis on agreement. The length penalty, weighted by $w_\ell$, discourages reasoning beyond the target word count $L_\text{tgt}$, with $\ell_j$ denoting the reasoning length of response $j$. Unlike a binary majority-match reward, this formulation also credits minority answers according to their frequency.

\textbf{Trajectory agreement.} We compare reasoning embeddings across majority-answer responses:
\begin{equation}
r_\text{traj}^{(j)}=
\begin{cases}
d^{\gamma_d}s_j, & j\in\mathcal D_v,\ |\mathcal D_v|\geq N_\text{min},\\
0, & \text{otherwise},
\end{cases}
\label{eq:trajectoryreward}
\end{equation}
where $\mathcal D$ is the majority-answer group, $\mathcal D_v$ contains its responses with nonempty reasoning, $N_\text{min}$ is the minimum number of such responses, and $d=|\mathcal D|/M$. The score $s_j\in[0,1]$ measures transformed cosine similarity to the normalized mean reasoning embedding of $\mathcal D_v$, while $\gamma_d$ controls density weighting. This rewards reasoning consistency without verifying correctness.

{All responses in the majority answer group are compared with the same trajectory center, and each of them also contributes to this center. A normalized embedding has similarity 1 with itself, so this adds the same amount to every response in the group. The ranking therefore depends only on how well a response's reasoning agrees with the others. The score values can still shift, which changes the weight of the trajectory term in the composite reward.}

{The majority group proportion $d$ is computed over all $M$ sampled responses, before any filtering. Removing responses with empty reasoning to form $\mathcal D_v$ does not change $d$. We then compute the composite rewards and keep the highest-reward half for the regular Solver update. With $M=14$, seven responses are kept. 
Their advantages use the reward mean and standard deviation of these seven responses (Eq.~\ref{eq:advantage}), and the group receives one gradient update. Neither the selection of these seven responses nor the advantage computation changes $d$, because $d$ is already fixed from all $M$ sampled responses.}

\textbf{Chain-of-thought quality.} The reward $r_\text{cot}^{(j)}\in[0,0.40]$ encourages explicit and specific reasoning through four components: \emph{presence}, \emph{length}, \emph{consistency}, and \emph{specificity}. A response is eligible only if it contains a \texttt{Think:} block of at least 15 words. Presence contributes $0.15$, while length contributes up to $0.10$, increasing with the length of the reasoning and reaching its maximum at 150 words.
Consistency contributes $0.10$ when the stated answer matches the majority answer and is mentioned in the reasoning. Specificity contributes $0.05$ when at least two types of visual cues are detected, including numbers, percentages, colors, sizes, or conditions. These signals reward reasoning quality through textual cues without directly verifying the cited visual evidence.

\subsubsection{{Skill-adaptive regularization and replay}}
\label{sec:preservation}

\textbf{Skill-adaptive KL penalty.} To limit policy drift when learning from under-represented skills, we scale the Solver's reference regularization using the same skill bonus
\begin{equation}  \beta(s)=\beta_c\cdot(1+2\,b_\text{skill}(s)),
  \label{eq:klbeta}
\end{equation}
where $\beta(s)$ replaces the Solver coefficient $\beta_s$ in Eq.~\ref{eq:solver_loss}, with $\beta_c$ denoting the adaptive base coefficient. 
{Under-represented skills receive stronger regularization toward the reference policy, which aims to limit policy drift during learning.} This scaling applies only to the Solver.

\textbf{Skill-balanced replay.} To maintain exposure to skills that appear less often during training, we store up to 50 retained responses per skill. After the supervision warmup, responses enter the buffer only when their question and majority answer pass the quality checks, and their answer agreement falls within a skill-specific range. The lower bound increases for skills with low agreement over their latest 50 dialogue turns, while the upper bound excludes highly consensual questions. A default agreement estimate is used when history is limited. Every $F$ training steps, we sample one response from each non-empty skill buffer, skipping entries whose question matches the current training question. Each replay update uses one stored response, with its stored reward $r_\text{replay}$ serving directly as the advantage, together with the current skill-adaptive regularization. 
{These updates keep earlier skills in view during training. Replay does not compute a group-relative advantage, because each update uses one stored response. The saved composite reward acts as a fixed training weight, not a new score from the current Solver. This lets us reuse earlier responses without new generation or reward computation.}

\subsection{Overall Training Procedure}
\label{sec:overall}

At each training step, TerraEvo samples an image record, selects an under-represented target skill, and runs a multi-turn Socratic dialogue. Each turn combines skill verification, Solver answer sampling, quality assessment, and question reward computation. After the dialogue, the highest-reward question is selected, and its existing responses are evaluated using the composite Solver reward. The highest-reward half form the regular Solver update, while eligible responses are also stored in the corresponding skill buffer. 
Every $F$ steps, TerraEvo performs skill-balanced replay updates for the Solver, followed by a Proposer update using the selected question's generated output and reward (Eq.~\ref{eq:reinforce}). The two roles adapt their regularization coefficients independently. The complete training procedure is provided in Algorithm~\ref{alg:main} in Appendix~\ref{app:training_algorithm}.

\begin{table}[t]
\centering
\caption{Zero-shot accuracy (\%) across five remote-sensing (RS) VQA benchmarks, comparing TerraEvo with closed-source, open-source, and domain-specific RS MLLMs.  Average denotes the unweighted mean across benchmarks. Bold indicates the best result in each column, including ties.}
\label{tab:rs_benchmark_comparison}
\scalebox{0.85}{
\begin{tabular}{@{}l ccccc c@{}}
\toprule
\textbf{Model} & \textbf{GeoBench-VLM}  & \textbf{RSHR-Bench} & \textbf{XLRS-Bench} & \textbf{MME-RealWorld-RS} & \textbf{LHRS-Bench} & \textbf{Average} \\
\midrule
\multicolumn{7}{l}{\textcolor{headertext}{\textit{\textbf{Closed-Source MLLMs}}}} \\
\rowcolor{closedrow}
GPT-4o   ~\citep{hurst2024gpt}              & 41.1 & 53.9 & 44.5 & 49.7 & 66.9 & 51.2 \\
\rowcolor{closedrow}
GPT-5    ~\citep{singh2025openai}           & 42.7 & 54.5 & 43.2 & 54.2 & \textbf{74.2} & 53.8 \\
\midrule
\multicolumn{7}{l}{\textcolor{headertext}{\textit{\textbf{Open-Source MLLMs}}}} \\
\rowcolor{openrow}
InternVL2.5-8B     \citep{chen2024expanding}    & 37.7 & 54.2 & 46.4 & 47.2 & 61.4 & 49.4 \\
\rowcolor{openrow}
InternVL3.5-8B    \citep{wang2025internvl3}     & 37.9 & 52.2 & 51.0 & 47.5 & 59.2 & 49.6 \\
\rowcolor{openrow}
InternVL3-8B  \citep{zhu2025internvl3}        & 40.4 & 49.1 & 45.0  & 50.9 & 61.9 & 49.5 \\
\rowcolor{openrow}
LLaVA1.5-7B   \citep{liu2024improved}        & 29.5 & 28.4 & 26.5 & 22.2 & 42.1 & 29.7 \\
\rowcolor{openrow}
LLaVA-OneVision-7B \citep{li2024llava}   & 36.5 & 48.0 & 43.9 & 49.2 & 63.0 & 48.1 \\
\rowcolor{openrow}
Qwen2.5-VL-3B    \citep{bai2025qwen2}    & 36.4 & 47.4 & 42.1 & 30.5 & 61.3 & 43.5 \\
\rowcolor{openrow}
Qwen2.5-VL-7B   \citep{bai2025qwen2}        & 41.7 & 49.7 & 45.8 & 39.7 & 58.9 & 47.2 \\
\rowcolor{openrow}
Qwen3-VL-4B   \citep{bai2025qwen3}        & 39.3 & 54.2 & 49.6  & 51.2 & 64.1 & 51.7 \\
\rowcolor{openrow}
Qwen3-VL-8B      \citep{bai2025qwen3}         & 42.2 & 53.8 & 50.1  & {57.1} & 62.4 & 53.1 \\
\midrule
\multicolumn{7}{l}{\textcolor{headertext}{\textit{\textbf{Domain-Specific Remote Sensing MLLMs}}}} \\
\rowcolor{rsrow}
GeoChat   \citep{kuckreja2024geochat}            & 19.5 & 29.6 & 26.6  & 27.9 & 31.1 & 26.9 \\
\rowcolor{rsrow}
EarthDial  \citep{soni2025earthdial}           & 32.3 & 45.8 & 39.7 & 26.6 & 51.3 & 39.1 \\
\rowcolor{rsrow}
VHM   \citep{pang2025vhm}                & 33.7 & 29.5 & 26.4 & 22.9 & 45.1 & 31.5 \\
\rowcolor{rsrow}
GeoLLaVA-8K  \citep{wang2026geollava}         & 29.7 & 46.1 & {51.4}  & 28.0 & 36.8 & 38.4 \\
\rowcolor{rsrow}
ZoomEarth    \citep{liu2026zoomearth}         & 31.4 & 42.4 & 30.9   & 38.2 & 47.4 & 38.1 \\
\rowcolor{rsrow}
Geoeyes       \citep{wang2026geoeyes}        & 35.6 & \textbf{55.0} & \textbf{54.2}  & 43.5 & 61.8 & 50.0 \\
\rowcolor{rsrow}
GeoVista  \citep{zhu2026geovista}            & 38.4  & 51.9 & 50.0 & 49.8 & 55.4 & 49.1 \\
\midrule
\multicolumn{7}{l}{\textcolor{headertext}{\textit{\textbf{Self-Evolving}}}} \\
\rowcolor{oursrow}
\textbf{TerraEvo (Ours)} & 43.6 & \textbf{55.0} & 50.4 & 55.9 & 66.1 & 54.2 \\
\rowcolor{oursrow}
\textbf{{TerraEvo 8B} (Ours)} & {\textbf{43.7}} & {54.5} & {51.4} & {\textbf{58.7}} & {64.8} & {\textbf{54.6}} \\
\bottomrule
\end{tabular}
}
\end{table}


\section{Experimental Results}
\label{sec:main_results}

\subsection{Implementation Details}
\label{sec:impl_details}

We initialize both the Proposer and Solver with Qwen3-VL-4B-Instruct \citep{bai2025qwen3}, using separate LoRA adapters on a shared backbone (rank 16, $\alpha_\text{LoRA}=32$, dropout $0.05$, applied to all attention and MLP projections), with the vision encoder frozen. Training runs for $3$K steps on 4 NVIDIA A100 80GB GPUs in bfloat16 precision with AdamW, a learning rate of $10^{-6}$, weight decay of $0.01$, and gradient clipping at $1.0$. The Solver generates $M=14$ responses per question. The Socratic chain runs for up to $K_\text{max}=5$ turns with an answer-agreement stopping threshold of $\tau_\text{stop}=0.70$ (Section~\ref{sec:socratic}), and the Proposer is updated every $F=2$ training steps. Further details are provided in Appendix~\ref{app:impl_details}.

Our training dataset consists of approximately 6{,}000 unlabeled images, with equal sampling across ten remote-sensing datasets and random sampling within each dataset: NWPU-RESISC \citep{cheng2017remote}, PatternNet \citep{zhou2018patternnet}, FMoW \citep{christie2018functional}, FGSCR-42  \citep{di2021public}, DOTA \citep{ding2021object}, DIOR \citep{li2020object}, FAIR-1M \citep{sun2022fair1m}, DIOR-RSVG \citep{zhan2023rsvg}, RSVQA \citep{lobry2020rsvqa}, and xBD~\citep{gupta2019creating}. 
These datasets span scene classification, object detection, ship and aircraft recognition, visual grounding, visual question answering, and building-damage assessment, providing varied visual contexts for skill-targeted question generation. TerraEvo generates its training questions and learning signals from these images without using the datasets' provided metadata or label annotations.
{Images are sampled only from the training splits, and we checked that none of them overlap with the test benchmark images. All accuracy results come from a single run with seed 42, so we do not report uncertainty intervals. We use no validation set. All experiments and analyses use the 4B model, except TerraEvo 8B in Table~\ref{tab:rs_benchmark_comparison}, which is trained from Qwen3-VL-8B-Instruct.}

\subsection{Experimental Results}
\label{sec:main_results_table}
Table~\ref{tab:rs_benchmark_comparison} compares TerraEvo with closed-source, general-purpose open-source, and domain-specific remote-sensing MLLMs on GeoBench-VLM \citep{danish2025geobench}, RSHR-Bench \citep{dang2025benchmark}, XLRS-Bench \citep{wang2025xlrs}, MME-RealWorld-RS \citep{zhang2025mme}, and LHRS-Bench \citep{muhtar2024lhrs}.
TerraEvo achieves the highest average accuracy of $54.2\%$ across five benchmarks, outperforming all evaluated closed-source, open-source, and remote-sensing-specific MLLMs. GPT-5 leads the closed-source models at $53.8\%$, while Qwen3-VL-8B and Geoeyes lead the open-source and remote-sensing-specific groups, obtaining scores of $53.1\%$ and $50.0\%$, respectively.  Compared with its Qwen3-VL-4B backbone, TerraEvo increases average accuracy from $51.7\%$ to $54.2\%$, a gain of $2.5$ percentage points, without additional human annotations or an external judge during self-evolution.
{Table~\ref{tab:rs_benchmark_comparison} also reports TerraEvo trained from Qwen3-VL-8B-Instruct. TerraEvo 8B improves over the base 8B model on all five benchmarks and reaches an average of 54.6\%. Compared with TerraEvo 4B, it is higher on GeoBench-VLM, XLRS-Bench, and MME-RealWorld-RS, and lower on RSHR-Bench and LHRS-Bench.}

\subsection{Ablation Studies}
\label{sec:ablation}

We evaluate the contribution of each TerraEvo component by removing individual mechanisms while keeping the backbone VLM, training data, and training budget of 3K steps fixed. Table~\ref{tab:t1_ablation} compares TerraEvo with baselines and ablated configurations, all using the same Qwen3-VL-4B-Instruct backbone. All results report average accuracy (\%) on GeoBench-VLM.


\begin{wraptable}{r}{0.5\textwidth}
\centering
\vspace{-0.5cm}
\caption{Component ablations of TerraEvo, reporting average accuracy (\%). All baselines use the same Qwen3-VL-4B-Instruct backbone.}
\label{tab:t1_ablation}
\scalebox{0.8}{
\begin{tabular}{@{}l r@{}}
\toprule
\textbf{Configuration} & \textbf{Acc. (\%)} \\
\midrule
Zero-shot backbone & 39.3 \\
Naive self-play (baseline) & 40.2 \\
EvoLMM & 40.1 \\
iReasoner & 40.3 \\
\textbf{TerraEvo (Ours)}  & \textbf{43.6} \\
\midrule
\multicolumn{2}{@{}l}{\textit{Optimization}} \\
\quad Frozen Proposer & 42.6 \\
\quad Retain top 25\% of Solver responses & 42.8 \\
\quad Retain all Solver responses & 43.1 \\
\midrule
\multicolumn{2}{@{}l}{\textit{Quality Supervision (\S\ref{sec:router})}} \\
\quad w/o question-validity check $\rho$ & 41.8 \\
\midrule
\multicolumn{2}{@{}l}{\textit{Skill Balancing (\S\ref{sec:tracker})}} \\
\quad w/o skill guidance (generic Proposer) & 41.8 \\
\quad w/o hard-forcing & 42.9 \\
\quad w/o diversity hint & 42.3 \\
\quad w/o skill bonus & 42.8 \\
\midrule
\multicolumn{2}{@{}l}{\textit{Knowledge Preservation (\S\ref{sec:preservation})}} \\
\quad w/o skill-adaptive regularization & 42.1 \\
\quad Uniform replay instead of skill-balanced replay & 42.9 \\
\midrule
\multicolumn{2}{@{}l}{\textit{Solver Reward (\S\ref{sec:reward})}} \\
\quad w/o trajectory agreement $r_\text{traj}$ & 41.9 \\
\quad w/o CoT reward $r_\text{cot}$ & 42.0 \\
\midrule
\multicolumn{2}{@{}l}{\textit{Combined Ablation}} \\
\quad Frozen Proposer and w/o CoT reward & 40.7 \\
\bottomrule

\end{tabular}
}
\vspace{-0.3cm}
\end{wraptable}
\noindent\textbf{Overall contributions.}
The zero-shot backbone achieves $39.3\%$, and single-round naive self-play with answer-agreement supervision improves this only slightly to $40.2\%$. Prior self-evolving methods yield similarly small gains. EvoLMM, which uses continuous self-consistency rewards, reaches $40.1\%$, and iReasoner, which adds trajectory agreement, reaches $40.3\%$. TerraEvo achieves $43.6\%$, the highest accuracy among all methods and a clear margin over every baseline.

\noindent\textbf{Optimization and quality supervision.}
Freezing the Proposer reduces accuracy to $42.6\%$, supporting the benefit of adapting question generation alongside Solver learning. Retaining the highest-reward $25\%$ of Solver responses yields $42.8\%$, while retaining all responses yields $43.1\%$. TerraEvo achieves $43.6\%$ by retaining the top half of rollouts. Removing the question-validity check $\rho(x,q,\hat k)$ reduces accuracy to $41.8\%$, indicating that validity supervision provides useful guidance beyond answer agreement.

\noindent\textbf{Skill balancing and knowledge preservation.}
Replacing skill-guided generation with a generic Proposer removes the skill-aware prompt, diversity hint, hard-forcing, and skill-bonus reward, reducing accuracy to $41.8\%$. Individually removing hard-forcing, the diversity hint, or skill-adaptive regularization lowers accuracy by $0.7$, $1.3$, and $1.5$ percentage points, respectively. Removing the skill-bonus reward yields $42.8\%$, while replacing skill-balanced replay with uniform replay yields $42.9\%$. These results support the contributions of targeted generation and skill-aware learning to the full framework.

\noindent{\textbf{Retention of earlier performance.} We compare the predictions of a saved TerraEvo run at steps 1,000 and 3,000 on the same 3,211 GeoBench-VLM questions. Of the 1,604 questions answered correctly at step 1,000, 1,532 are still correct at step 3,000 (95.51\% retention). Between these steps, 120 incorrect answers become correct and 72 correct answers become incorrect, a net gain of 48. The Solver therefore keeps most of its earlier correct answers and gains new ones.}

{This analysis covers the full framework only. The ablations in Table~\ref{tab:t1_ablation} show that skill-adaptive regularization and skill-balanced replay each improve final accuracy. Together, the results show retained performance, but they do not separate the effect of each mechanism on retention.}

\begin{wraptable}{r}{0.5\textwidth}
\vspace{-0.5cm}
\centering
\caption{Effect of dialogue length and Solver conditioning{, with the two baselines. GPU hours are the estimated total over four A100 GPUs for 3K steps. For example, 920.97 GPU hours is about 230 hours of wall clock time.}}
\vspace{-0.2cm}
\label{tab:t2_socratic}
\scalebox{0.85}{
\begin{tabular}{@{}l r@{} r@{}}
\toprule
\textbf{{Model \&} Configuration}  & \textbf{{GPU hrs}}  & \textbf{Acc. (\%)} \\
\midrule
{EvoLMM} & {317.66} & {40.1} \\
{iReasoner} & {317.67} & {40.3} \\
\midrule
$K_\text{max}=1$ (single turn) & {719.43} & 41.9 \\
$K_\text{max}=3$ & {715.08} & 42.3 \\
$K_\text{max}=5$ (\textbf{TerraEvo}) & {920.97}  & \textbf{43.6} \\
$K_\text{max}=7$ & {1,269.32} & 42.7 \\
\midrule
\multicolumn{2}{@{}l}{\textit{Conditioning ablation at $K_\text{max}=5$}} \\
w/o Solver-conditioned follow-ups & {879.32} & 42.1 \\
\bottomrule
\end{tabular}
}
\vspace{-0.3cm}
\end{wraptable}

\noindent\textbf{Composite Solver reward.}
Removing trajectory agreement $r_\text{traj}$ reduces accuracy to $41.9\%$, while removing the CoT reward $r_\text{cot}$ reduces it to $42.0\%$. Combining a frozen Proposer with removal of $r_\text{cot}$ further lowers accuracy to $40.7\%$. This combined reduction highlights the value of retaining both adaptive question generation and CoT-quality feedback.

\noindent\textbf{Socratic dialogue.}
Table~\ref{tab:t2_socratic} examines the maximum dialogue length. Accuracy increases from $41.9\%$ with one turn to $42.3\%$ with three turns and peaks at $43.6\%$ with five turns. Increasing the limit to seven turns yields $42.7\%$, suggesting that additional turns do not necessarily improve learning. With $K_\text{max}=5$, removing Solver-conditioned follow-ups reduces accuracy to $42.1\%$. This comparison supports the importance of using the Solver's answer disagreement to guide subsequent questions.

{Table~\ref{tab:t2_socratic} also reports the estimated training cost for 3K steps. GPU hours are the total over four A100 GPUs, so the 920.97 GPU hours of TerraEvo correspond to about 230 hours of wall clock time. We estimate them from the observed average time per step. All configurations use Qwen3-VL-4B-Instruct. TerraEvo uses 14 Solver responses of up to 512 tokens and updates the Proposer every two steps. The iReasoner timing run uses five responses of up to 256 tokens and updates every five steps. TerraEvo trains on the seven highest-reward responses in one group update, while the iReasoner implementation we inspected makes five separate updates. Replay and quality checks stay active even with one dialogue turn and add further cost. TerraEvo costs about 2.9 times more than EvoLMM and iReasoner.}

\begin{wraptable}{r}{0.5\textwidth}
\vspace{-0.5cm}
\centering
\caption{Cumulative CoT reward ablations.}
\vspace{-0.2cm}
\label{tab:t3_cot}
\scalebox{1.0}{
\begin{tabular}{@{}l r@{}}
\toprule
\textbf{Active CoT components} & \textbf{Acc. (\%)} \\
\midrule
None & 42.0 \\
Specificity & 42.3 \\
Specificity, consistency & 42.5 \\
Specificity, consistency, length & 42.8 \\
All four (\textbf{TerraEvo})  & \textbf{43.6} \\
\bottomrule
\end{tabular}
}
\vspace{-1.0cm}
\end{wraptable}

\noindent\textbf{CoT reward components.}
Table~\ref{tab:t3_cot} progressively adds the components of $r_\text{cot}$. Specificity improves accuracy from $42.0\%$ to $42.3\%$, followed by consistency ($42.5\%$) and length ($42.8\%$). Adding presence completes the reward, reaching $43.6\%$, a gain of $1.6$ percentage points over no CoT reward.

\section{Conclusion}
\label{sec:conclusion}

We introduced TerraEvo, a self-evolving framework that improves EO vision-language models using unlabeled imagery without additional human annotations or an external judge. TerraEvo combines skill-targeted Socratic dialogue, quality supervision, and adaptive question rewards with composite Solver rewards and knowledge preservation. Across five remote-sensing benchmarks, it improves average accuracy from $51.7\%$ to $54.2\%$, achieving the highest average among the evaluated models. {These gains are largest on several counting and perception tasks, while results on reasoning tasks are mixed.} Ablations support the contributions of Solver-conditioned follow-ups, skill balancing, and complementary reward components.
TerraEvo relies on internal verification and a predefined skill taxonomy, which may limit its ability to detect shared prediction errors and to accommodate new task types. Future work will address these limitations through stronger visual verification to catch shared errors and adaptive skill discovery to support new tasks. We also plan to extend TerraEvo to larger models, segmentation tasks, and additional EO modalities such as SAR and multispectral imagery.

\subsubsection*{Disclosure of AI Use}
We used a large language model to improve the manuscript’s language and clarity.
The authors are fully responsible for all ideas, experiments, and claims.

\FloatBarrier
\clearpage
\bibliographystyle{plainnat}
\bibliography{references}

@inproceedings{wu2025meta,
  title={Meta-rewarding language models: Self-improving alignment with llm-as-a-meta-judge},
  author={Wu, Tianhao and Yuan, Weizhe and Golovneva, Olga and Xu, Jing and Tian, Yuandong and Jiao, Jiantao and Weston, Jason E and Sukhbaatar, Sainbayar},
  booktitle={Proceedings of the 2025 Conference on Empirical Methods in Natural Language Processing},
  pages={11548--11565},
  year={2025}
}

@article{qiu2026duel,
  title={DUEL: Adversarial Self-Play for Multimodal Reasoning},
  author={Qiu, Lin and Zeng, Hanqing and Liu, Yao and Sun, Bingjun and Liao, Guangdeng and Liu, Ji},
  journal={arXiv preprint arXiv:2605.24794},
  year={2026}
}

@article{chen2025c2,
  title={C2-evo: Co-evolving multimodal data and model for self-improving reasoning},
  author={Chen, Xiuwei and Hu, Wentao and Li, Hanhui and Zhou, Jun and Chen, Zisheng and Cao, Meng and Zeng, Yihan and Zhang, Kui and Yuan, Yu-Jie and Han, Jianhua and others},
  year={2025}
}

@inproceedings{li2026decouple,
  title={Decouple to generalize: Context-first self-evolving learning for data-scarce vision-language reasoning},
  author={Li, Tingyu and Sun, Zheng and Wei, Jingxuan and He, Conghui and Wu, Lijun and Tan, Cheng},
  booktitle={Proceedings of the IEEE/CVF Conference on Computer Vision and Pattern Recognition},
  pages={29357--29366},
  year={2026}
}

@inproceedings{huang2026r,
  title={R-zero: Self-evolving reasoning llm from zero data},
  author={Huang, Chengsong and Yu, Wenhao and Wang, Xiaoyang and Zhang, Hongming and Li, Zongxia and Li, Ruosen and Huang, Jiaxin and Mi, Haitao and Yu, Dong},
  booktitle={International Conference on Learning Representations},
  volume={2026},
  pages={130770--130790},
  year={2026}
}

@inproceedings{he2026visplay,
  title={VisPlay: Self-Evolving Vision-Language Models},
  author={He, Yicheng and Huang, Chengsong and Li, Zongxia and Huang, Jiaxin and Yang, Yonghui},
  booktitle={Proceedings of the IEEE/CVF Conference on Computer Vision and Pattern Recognition},
  pages={26274--26284},
  year={2026}
}

@article{cheng2017remote,
  title={Remote sensing image scene classification: Benchmark and state of the art},
  author={Cheng, Gong and Han, Junwei and Lu, Xiaoqiang},
  journal={Proceedings of the IEEE},
  volume={105},
  number={10},
  pages={1865--1883},
  year={2017},
  publisher={IEEE}
}

@inproceedings{christie2018functional,
  title={Functional map of the world},
  author={Christie, Gordon and Fendley, Neil and Wilson, James and Mukherjee, Ryan},
  booktitle={Proceedings of the IEEE Conference on Computer Vision and Pattern Recognition},
  pages={6172--6180},
  year={2018}
}

@article{zhou2018patternnet,
  title={PatternNet: A benchmark dataset for performance evaluation of remote sensing image retrieval},
  author={Zhou, Weixun and Newsam, Shawn and Li, Congmin and Shao, Zhenfeng},
  journal={ISPRS journal of photogrammetry and remote sensing},
  volume={145},
  pages={197--209},
  year={2018},
  publisher={Elsevier}
}

@inproceedings{sunil2026ireasoner,
  title={ireasoner: Trajectory-aware intrinsic reasoning supervision for self-evolving large multimodal models},
  author={Sunil, Meghana and Venmathimaran, Manikandarajan and Kavitha, Muthu Subash},
  booktitle={Findings of the Association for Computational Linguistics: ACL 2026},
  pages={29361--29372},
  year={2026}
}

@inproceedings{wang2026vision,
  title={Vision-Zero: Scalable VLM Self-Evolution via Multi-Agent Self-Play},
  author={Wang, Qinsi and Liu, Bo and Zhou, Tianyi and Shi, Jing and Lin, Yueqian and Chen, Yiran and Li, Hai and Wan, Kun and Zhao, Wentian},
  booktitle={International Conference on Learning Representations},
  volume={2026},
  pages={106716--106744},
  year={2026}
}

@article{ding2021object,
  title={Object detection in aerial images: A large-scale benchmark and challenges},
  author={Ding, Jian and Xue, Nan and Xia, Gui-Song and Bai, Xiang and Yang, Wen and Yang, Michael Ying and Belongie, Serge and Luo, Jiebo and Datcu, Mihai and Pelillo, Marcello and others},
  journal={IEEE transactions on pattern analysis and machine intelligence},
  volume={44},
  number={11},
  pages={7778--7796},
  year={2021},
  publisher={IEEE}
}

@article{li2020object,
  title={Object detection in optical remote sensing images: A survey and a new benchmark},
  author={Li, Ke and Wan, Gang and Cheng, Gong and Meng, Liqiu and Han, Junwei},
  journal={ISPRS journal of photogrammetry and remote sensing},
  volume={159},
  pages={296--307},
  year={2020},
  publisher={Elsevier}
}

@article{sun2022fair1m,
  title={FAIR1M: A benchmark dataset for fine-grained object recognition in high-resolution remote sensing imagery},
  author={Sun, Xian and Wang, Peijin and Yan, Zhiyuan and Xu, Feng and Wang, Ruiping and Diao, Wenhui and Chen, Jin and Li, Jihao and Feng, Yingchao and Xu, Tao and others},
  journal={ISPRS Journal of Photogrammetry and Remote Sensing},
  volume={184},
  pages={116--130},
  year={2022},
  publisher={Elsevier}
}

@article{lobry2020rsvqa,
  title={RSVQA: Visual question answering for remote sensing data},
author={Lobry, Sylvain and Marcos, Diego and Murray, Jesse and Tuia, Devis},
  journal={IEEE Transactions on Geoscience and Remote Sensing},
  volume={58},
  number={12},
  pages={8555--8566},
  year={2020},
  publisher={IEEE}
}

@inproceedings{gupta2019creating,
  title={Creating xBD: A dataset for assessing building damage from satellite imagery},
  author={Gupta, Ritwik and Goodman, Bryce and Patel, Nirav and Hosfelt, Ricky and Sajeev, Sandra and Heim, Eric and Doshi, Jigar and Lucas, Keane and Choset, Howie and Gaston, Matthew},
  booktitle={Proceedings of the IEEE/CVF conference on computer vision and pattern recognition workshops},
  pages={10--17},
  year={2019}
}

@article{di2021public,
  title={A public dataset for fine-grained ship classification in optical remote sensing images},
  author={Di, Yanghua and Jiang, Zhiguo and Zhang, Haopeng},
  journal={Remote Sensing},
  volume={13},
  number={4},
  pages={747},
  year={2021},
  publisher={MDPI}
}

@article{luo2024skysensegpt,
  title={Skysensegpt: A fine-grained instruction tuning dataset and model for remote sensing vision-language understanding},
  author={Luo, Junwei and Pang, Zhen and Zhang, Yongjun and Wang, Tingzhu and Wang, Linlin and Dang, Bo and Lao, Jiangwei and Wang, Jian and Chen, Jingdong and Tan, Yihua and others},
  journal={arXiv preprint arXiv:2406.10100},
  year={2024}
}

@inproceedings{soni2025earthdial,
  title={Earthdial: Turning multi-sensory earth observations to interactive dialogues},
  author={Soni, Sagar and Dudhane, Akshay and Debary, Hiyam and Fiaz, Mustansar and Munir, Muhammad Akhtar and Danish, Muhammad Sohail and Fraccaro, Paolo and Watson, Campbell D and Klein, Levente J and Khan, Fahad Shahbaz and others},
  booktitle={Proceedings of the Computer Vision and Pattern Recognition Conference},
  pages={14303--14313},
  year={2025}
}

@article{hurst2024gpt,
  title={Gpt-4o system card},
  author={Hurst, Aaron and Lerer, Adam and Goucher, Adam P and Perelman, Adam and Ramesh, Aditya and Clark, Aidan and Ostrow, AJ and Welihinda, Akila and Hayes, Alan and Radford, Alec and others},
  journal={arXiv preprint arXiv:2410.21276},
  year={2024}
}

@article{singh2025openai,
  title={Openai gpt-5 system card},
  author={Singh, Aaditya and Fry, Adam and Perelman, Adam and Tart, Adam and Ganesh, Adi and El-Kishky, Ahmed and McLaughlin, Aidan and Low, Aiden and Ostrow, AJ and Ananthram, Akhila and others},
  journal={arXiv preprint arXiv:2601.03267},
  year={2025}
}

@article{zhang2024earthgpt,
  title={Earthgpt: A universal multi-modal large language model for multi-sensor image comprehension in remote sensing domain},
  author={Zhang, Wei and Cai, Miaoxin and Zhang, Tong and Zhuang, Yin and Mao, Xuerui},
  journal={IEEE Transactions on Geoscience and Remote Sensing},
  year={2024},
  publisher={IEEE}
}

@inproceedings{pang2025vhm,
  title={Vhm: Versatile and honest vision language model for remote sensing image analysis},
  author={Pang, Chao and Weng, Xingxing and Wu, Jiang and Li, Jiayu and Liu, Yi and Sun, Jiaxing and Li, Weijia and Wang, Shuai and Feng, Litong and Xia, Gui-Song and others},
  booktitle={Proceedings of the AAAI Conference on Artificial Intelligence},
  volume={39},
  number={6},
  pages={6381--6388},
  year={2025}
}

@article{wang2026geollava,
  title={Geollava-8k: Scaling remote-sensing multimodal large language models to 8k resolution},
  author={Wang, Fengxiang and Chen, Mingshuo and Li, Yueying and Wang, Di and Wang, Haotian and Guo, Zonghao and Wang, Zefan and Boqi, Shan and Lan, Long and Wang, Yulin and others},
  journal={Advances in Neural Information Processing Systems},
  volume={38},
  pages={159185--159218},
  year={2026}
}

@article{zhan2023rsvg,
  title={Rsvg: Exploring data and models for visual grounding on remote sensing data},
  author={Zhan, Yang and Xiong, Zhitong and Yuan, Yuan},
  journal={IEEE Transactions on Geoscience and Remote Sensing},
  volume={61},
  pages={1--13},
  year={2023},
  publisher={IEEE}
}

@inproceedings{kuckreja2024geochat,
  title={Geochat: Grounded large vision-language model for remote sensing},
  author={Kuckreja, Kartik and Danish, Muhammad Sohail and Naseer, Muzammal and Das, Abhijit and Khan, Salman and Khan, Fahad Shahbaz},
  booktitle={Proceedings of the IEEE/CVF Conference on Computer Vision and Pattern Recognition},
  pages={27831--27840},
  year={2024}
}

@inproceedings{muhtar2024lhrs,
  title={Lhrs-bot: Empowering remote sensing with vgi-enhanced large multimodal language model},
  author={Muhtar, Dilxat and Li, Zhenshi and Gu, Feng and Zhang, Xueliang and Xiao, Pengfeng},
  booktitle={European Conference on Computer Vision},
  pages={440--457},
  year={2024},
  organization={Springer}
}

@article{zhang2026geo,
  title={Geo-R1: Improving few-shot geospatial referring expression understanding with reinforcement fine-tuning},
  author={Zhang, Zilun and Guan, Zian and Zhao, Tiancheng and Shen, Haozhan and Cai, Yuxiang and Su, Zhonggen and Shang, Yongheng and Liu, Zhaojun and Yin, Jianwei and Li, Xiang},
  journal={ISPRS Journal of Photogrammetry and Remote Sensing},
  volume={237},
  pages={113--129},
  year={2026},
  publisher={Elsevier}
}

@article{chen2024expanding,
  title={Expanding performance boundaries of open-source multimodal models with model, data, and test-time scaling},
  author={Chen, Zhe and Wang, Weiyun and Cao, Yue and Liu, Yangzhou and Gao, Zhangwei and Cui, Erfei and Zhu, Jinguo and Ye, Shenglong and Tian, Hao and Liu, Zhaoyang and others},
  journal={arXiv preprint arXiv:2412.05271},
  year={2024}
}

@article{zhu2025internvl3,
  title={Internvl3: Exploring advanced training and test-time recipes for open-source multimodal models},
  author={Zhu, Jinguo and Wang, Weiyun and Chen, Zhe and Liu, Zhaoyang and Ye, Shenglong and Gu, Lixin and Tian, Hao and Duan, Yuchen and Su, Weijie and Shao, Jie and others},
  journal={arXiv preprint arXiv:2504.10479},
  year={2025}
}

@article{li2024llava,
  title={Llava-onevision: Easy visual task transfer},
  author={Li, Bo and Zhang, Yuanhan and Guo, Dong and Zhang, Renrui and Li, Feng and Zhang, Hao and Zhang, Kaichen and Zhang, Peiyuan and Li, Yanwei and Liu, Ziwei and others},
  journal={arXiv preprint arXiv:2408.03326},
  year={2024}
}

@article{bai2025qwen3,
  title={Qwen3-vl technical report},
  author={Bai, Shuai and Cai, Yuxuan and Chen, Ruizhe and Chen, Keqin and Chen, Xionghui and Cheng, Zesen and Deng, Lianghao and Ding, Wei and Gao, Chang and Ge, Chunjiang and others},
  journal={arXiv preprint arXiv:2511.21631},
  year={2025}
}

@article{zhu2026geovista,
  title={GeoVista: Visually Grounded Active Perception for Vision-Language Understanding of Ultra-High-Resolution Remote Sensing Images},
  author={Zhu, Jiashun and Fu, Ronghao and Hu, Jiasen and Huang, Jing and Xing, Nachuan and Yang, Bo},
  journal={arXiv preprint arXiv:2605.14475},
  year={2026}
}

@inproceedings{danish2025geobench,
  title={Geobench-vlm: Benchmarking vision-language models for geospatial tasks},
  author={Danish, Muhammad and Munir, Muhammad Akhtar and Shah, Syed Roshaan Ali and Kuckreja, Kartik and Khan, Fahad Shahbaz and Fraccaro, Paolo and Lacoste, Alexandre and Khan, Salman},
  booktitle={Proceedings of the IEEE/CVF International Conference on Computer Vision},
  pages={7132--7142},
  year={2025}
}

@article{dang2025benchmark,
  title={A benchmark for ultra-high-resolution remote sensing mllms},
  author={Dang, Yunkai and Zhu, Meiyi and Wang, Donghao and Zhang, Yizhuo and Yang, Jiacheng and Fan, Qi and Yang, Yuekun and Li, Wenbin and Miao, Feng and Gao, Yang},
  journal={arXiv preprint arXiv:2512.17319},
  year={2025}
}

@inproceedings{wang2025xlrs,
  title={Xlrs-bench: Could your multimodal llms understand extremely large ultra-high-resolution remote sensing imagery?},
  author={Wang, Fengxiang and Wang, Hongzhen and Guo, Zonghao and Wang, Di and Wang, Yulin and Chen, Mingshuo and Ma, Qiang and Lan, Long and Yang, Wenjing and Zhang, Jing and others},
  booktitle={2025 IEEE/CVF Conference on Computer Vision and Pattern Recognition (CVPR)},
  pages={14325--14336},
  year={2025},
  organization={IEEE}
}

@inproceedings{zhang2025mme,
  title={Mme-realworld: Could your multimodal llm challenge high-resolution real-world scenarios that are difficult for humans?},
  author={Zhang, YiFan and Zhang, Huanyu and Tian, Haochen and Fu, Chaoyou and Zhang, Shuangqing and Wu, Junfei and Li, Feng and Wang, Kun and Wen, Qingsong and Zhang, Zhang and others},
  booktitle={International Conference on Learning Representations},
  volume={2025},
  pages={89655--89701},
  year={2025}
}

@inproceedings{fiaz2025hyret,
  title={Hyret-change: A hybrid retentive network for remote sensing change detection},
  author={Fiaz, Mustansar and Noman, Mubashir and Debary, Hiyam and Ali, Kamran and Cholakkal, Hisham},
  booktitle={IGARSS 2025-2025 IEEE International Geoscience and Remote Sensing Symposium},
  pages={7209--7213},
  year={2025},
  organization={IEEE}
}

@inproceedings{yao2026remotereasoner,
  title={Remotereasoner: Towards unifying geospatial reasoning workflow},
  author={Yao, Liang and Liu, Fan and Lu, Hongbo and Zhang, Chuanyi and Min, Rui and Xu, Shengxiang and Di, Shimin and Peng, Pai},
  booktitle={Proceedings of the AAAI Conference on Artificial Intelligence},
  volume={40},
  number={14},
  pages={11883--11891},
  year={2026}
}

@article{gupta2019xbd,
  title={xbd: A dataset for assessing building damage from satellite imagery},
  author={Gupta, Ritwik and Hosfelt, Richard and Sajeev, Sandra and Patel, Nirav and Goodman, Bryce and Doshi, Jigar and Heim, Eric and Choset, Howie and Gaston, Matthew},
  journal={arXiv preprint arXiv:1911.09296},
  year={2019}
}

@inproceedings{danish2026terrafm,
  title={TerraFM: A scalable foundation model for unified multisensor earth observation},
  author={Danish, Muhammad Sohail and Munir, Muhammad Akhtar and Shah, Syed and Khan, Muhammad Haris and Anwer, Rao and Laaksonen, Jorma and Khan, Fahad and Khan, Salman},
  booktitle={International Conference on Learning Representations},
  volume={2026},
  pages={12787--12809},
  year={2026}
}

@article{wang2026geoeyes,
  title={GeoEyes: On-Demand Visual Focusing for Evidence-Grounded Understanding of Ultra-High-Resolution Remote Sensing Imagery},
  author={Wang, Fengxiang and Chen, Mingshuo and Li, Yueying and Yang, Yajie and Zhang, Yifan and Lan, Long and Yang, Xue and Sun, Hongda and Wang, Yulin and Wang, Di and others},
  journal={arXiv preprint arXiv:2602.14201},
  year={2026}
}

@inproceedings{liu2026zoomearth,
  title={Zoomearth: Active perception for ultra-high-resolution geospatial vision-language tasks},
  author={Liu, Ruixun and Fu, Bowen and Song, Jiayi and Li, Kaiyu and Li, Wanchen and Xue, Lanxuan and Qiao, Hui and Zhang, Weizhan and Meng, Deyu and Cao, Xiangyong},
  booktitle={Proceedings of the IEEE/CVF Conference on Computer Vision and Pattern Recognition},
  pages={34877--34888},
  year={2026}
}

@inproceedings{liu2024improved,
  title={Improved baselines with visual instruction tuning},
  author={Liu, Haotian and Li, Chunyuan and Li, Yuheng and Lee, Yong Jae},
  booktitle={2024 IEEE/CVF Conference on Computer Vision and Pattern Recognition (CVPR)},
  pages={26286--26296},
  year={2024},
  organization={IEEE}
}

@article{wang2025internvl3,
  title={Internvl3. 5: Advancing open-source multimodal models in versatility, reasoning, and efficiency},
  author={Wang, Weiyun and Gao, Zhangwei and Gu, Lixin and Pu, Hengjun and Cui, Long and Wei, Xingguang and Liu, Zhaoyang and Jing, Linglin and Ye, Shenglong and Shao, Jie and others},
  journal={arXiv preprint arXiv:2508.18265},
  year={2025}
}

@article{fiaz2025geovlm,
  title={Geovlm-r1: Reinforcement fine-tuning for improved remote sensing reasoning},
  author={Fiaz, Mustansar and Debary, Hiyam and Fraccaro, Paolo and Paudel, Danda and Van Gool, Luc and Khan, Fahad and Khan, Salman},
  journal={arXiv preprint arXiv:2509.25026},
  year={2025}
}

@inproceedings{liu2026towards,
  title={Towards faithful reasoning in remote sensing: A perceptually-grounded geospatial chain-of-thought for vision-language models},
  author={Liu, Jiaqi and Sun, Lang and Fu, Ronghao and Yang, Bo},
  booktitle={International Conference on Learning Representations},
  volume={2026},
  pages={6535--6563},
  year={2026}
}

@article{bai2025qwen2,
  title={Qwen2. 5-vl technical report},
  author={Bai, Shuai and Chen, Keqin and Liu, Xuejing and Wang, Jialin and Ge, Wenbin and Song, Sibo and Dang, Kai and Wang, Peng and Wang, Shijie and Tang, Jun and others},
  journal={arXiv preprint arXiv:2502.13923},
  year={2025}
}

@inproceedings{liu2025breaking,
  title={Breaking mental set to improve reasoning through diverse multi-agent debate},
  author={Liu, Yexiang and Cao, Jie and Li, Zekun and He, Ran and Tan, Tieniu},
  booktitle={International Conference on Learning Representations},
  volume={2025},
  pages={24666--24725},
  year={2025}
}

@article{zhao2026absolute,
  title={Absolute zero: Reinforced self-play reasoning with zero data},
  author={Zhao, Andrew and Wu, Yiran and Wu, Tong and Xu, Quentin and Yue, Yang and Lin, Matthieu and Wang, Shenzhi and Wu, Qingyun and Zheng, Zilong and Huang, Gao},
  journal={Advances in Neural Information Processing Systems},
  volume={38},
  pages={105816--105879},
  year={2026}
}

@article{thawakar2025evolmm,
  title={Evolmm: Self-evolving large multimodal models with continuous rewards},
  author={Thawakar, Omkar and Venkatraman, Shravan and Thawkar, Ritesh and Shaker, Abdelrahman and Cholakkal, Hisham and Anwer, Rao Muhammad and Khan, Salman and Khan, Fahad},
  journal={arXiv preprint arXiv:2511.16672},
  year={2025}
}

@inproceedings{yang2026spell,
  title={Spell: Self-play reinforcement learning for evolving long-context language models},
  author={Yang, Ziyi and Shen, Weizhou and Li, Chenliang and Chen, Ruijun and Wan, Fanqi and Yan, Ming and Quan, Xiaojun and Huang, Fei},
  booktitle={International Conference on Learning Representations},
  volume={2026},
  pages={59910--59942},
  year={2026}
}

@inproceedings{chen2024internvl,
  title={Internvl: Scaling up vision foundation models and aligning for generic visual-linguistic tasks},
  author={Chen, Zhe and Wu, Jiannan and Wang, Wenhai and Su, Weijie and Chen, Guo and Xing, Sen and Zhong, Muyan and Zhang, Qinglong and Zhu, Xizhou and Lu, Lewei and others},
  booktitle={Proceedings of the IEEE/CVF Conference on Computer Vision and Pattern Recognition},
  pages={24185--24198},
  year={2024}
}

@inproceedings{irvin2025teochat,
  title={Teochat: A large vision-language assistant for temporal earth observation data},
  author={Irvin, Jeremy and Liu, Emily and Chen, Joyce and Dormoy, Ines and Kim, Jinyoung and Khanna, Samar and Zheng, Zhuo and Ermon, Stefano},
  booktitle={International Conference on Learning Representations},
  volume={2025},
  pages={68883--68911},
  year={2025}
}

@article{li2026mm,
  title={Mm-zero: Self-evolving multi-model vision language models from zero data},
  author={Li, Zongxia and Du, Hongyang and Huang, Chengsong and Wu, Xiyang and Yu, Lantao and He, Yicheng and Xie, Jing and Wu, Xiaomin and Liu, Zhichao and Zhang, Jiarui and others},
  journal={arXiv preprint arXiv:2603.09206},
  year={2026}
}

\clearpage
\section{Appendix}

\subsection{Implementation Details}
\label{app:impl_details}

Both the Proposer and Solver are initialized from Qwen3-VL-4B-Instruct \citep{bai2025qwen3}, using separate LoRA adapters on a shared backbone. The adapters use rank $16$, $\alpha_\text{LoRA}=32$, and dropout $0.05$ across all attention and MLP projections, while the vision encoder remains frozen. We train for $3$K steps on 4 NVIDIA A100 80GB GPUs in bfloat16 precision using AdamW with a learning rate of $10^{-6}$, weight decay of $0.01$, and gradient-norm clipping at $1.0$. The Solver generates $M=14$ responses per question. The Socratic chain runs for up to $K_\text{max}=5$ turns and stops when answer agreement reaches $\tau_\text{stop}=0.70$ (Section~\ref{sec:socratic}). The Proposer is updated every $F=2$ training steps.

The Solver's base reference-regularization coefficient is initialized to $\beta_c=0.02$ and adjusted at rate $\eta=0.08$ toward a target of $0.02$. The skill tracker maintains $W=500$ resolved labels, with hard-forcing activated at $\tau_\text{force}=0.40$ and up to $R_\text{max}=3$ total generation attempts per turn. The confidence gate uses a base lower threshold of $\tau_\text{min}^\text{base}=0.45$ and an upper threshold of $\tau_\text{max}=0.75$. Quality supervision activates after $S_\text{warm}=200$ steps, and the skill and validity bonuses share weight $\lambda=0.40$.

The Proposer's difficulty reward uses $\alpha_d=0.60$, $\alpha_e=0.40$, and $\alpha_b=0.10$, with target entropy $\mu_H=1.60$ and bandwidth $\sigma_H=0.45$. The agreement moving average and the Proposer baseline use momentum $m_e=m_b=0.90$, with reference offset $\delta=0.12$, while a BLEU overlap threshold of $0.50$ controls the repetition penalty. The Solver's soft answer-agreement reward uses exponent $\gamma=0.60$ and a reasoning-length penalty with weight $w_\ell=0.05$ and target $L_\text{tgt}=150$ words. The trajectory and CoT reward weights use warmup fractions of $10\%$ and $5\%$, respectively, followed by linear ramps toward $w_\text{step}=0.70$ and $w_\text{cot}=0.30$. Solver and Proposer generations are capped at $512$ and $256$ tokens, respectively.

{\textbf{Answer extraction and normalization.}
We first look for the answer marker followed by a letter from A to E. If this fails, we look for a trailing answer letter, then for an isolated answer letter in the last 20 characters. The letter is converted to uppercase, so ``b'' and ``B'' are both recorded as ``B''. If no letter is found, the answer is ``unknown'', and it is counted like any other answer when computing answer frequencies.}

{\textbf{Generation settings.}
Both the Proposer and Solver use temperature 1.0 and top-p 1.0. The Proposer generates at most 256 new tokens and each Solver response at most 512 new tokens.}

{\textbf{Image processing.}
Images are converted to RGB and passed to the image processor that comes with the Qwen3-VL checkpoint. We do not resize images ourselves. The processor keeps the aspect ratio and keeps each image between 65,536 and 16,777,216 pixels, with patch size 16 and spatial merge size 2. These are its default settings for the 4B and 8B models, and images are not required to use the maximum size.}

{\textbf{Prompts and feedback.}
All Proposer, Solver, feedback, and verification prompts are reported in Appendix~\ref{app:prompts}. The feedback names the majority answer and up to four different minority answers from the previous turn, and asks the Proposer for a question that helps tell them apart. It does not give a known correct answer.}

\subsection{Reward Computation and Quality Control}
\label{app:reward_details}

We detail the trajectory reward, verification prompts, and adaptive replay and regularization mechanisms used in TerraEvo.

\subsubsection{Trajectory Agreement}
\label{app:trajectory_details}

Trajectory agreement measures reasoning similarity across responses sharing the majority answer. It complements soft answer agreement by distinguishing responses with the same answer according to their reasoning passages.

\noindent\textbf{Reasoning representation.}
Each response's reasoning passage is represented by an embedding $\mathbf h_j$. Let $\mathcal D$ denote the majority-answer group among the $M$ sampled responses, and let $\mathcal D_v\subseteq\mathcal D$ contain its responses with nonempty reasoning. {A reasoning embedding is a vector used to compare reasoning texts. We take it from the Solver's own input embedding layer. For each text, we average the embeddings of up to 64 tokens and scale the result to unit length. No separate embedding model is used. The similarity of two embeddings measures how much the reasoning texts agree, not whether their visual claims are correct.}

\noindent\textbf{Group center and similarity.}
When $|\mathcal D_v|\geq N_\text{min}$, we average the reasoning embeddings and normalize the result to obtain the group center
\begin{equation}
\bar{\mathbf h}=
\frac{1}{|\mathcal D_v|}
\sum_{i\in\mathcal D_v}\mathbf h_i,
\qquad
\mathbf g=
\frac{\bar{\mathbf h}}
{\|\bar{\mathbf h}\|_2+\varepsilon},
\label{eq:app_reasoning_center}
\end{equation}
where $\varepsilon=10^{-8}$ ensures numerical stability. Each response contributes to the center against which it is compared. Its similarity and the corresponding score in $[0,1]$ are
\begin{equation}
   \kappa_j=\operatorname{clip}\!\left(\frac{\mathbf h_j^\top\mathbf g}{\|\mathbf h_j\|_2+\varepsilon},-1,1\right),
   \qquad
   s_j=\frac{\kappa_j+1}{2}.
\label{eq:app_reasoning_similarity}
\end{equation}
Higher scores indicate closer agreement with the group's mean reasoning representation.

\noindent\textbf{Reward computation.}
The trajectory reward combines reasoning similarity with the majority group's proportion $d=|\mathcal D|/M$,
\begin{equation}
r_\text{traj}^{(j)}=
\begin{cases}
d^{\gamma_d}s_j,
& j\in\mathcal D_v,\ |\mathcal D_v|\geq N_\text{min},\\
0, & \text{otherwise},
\end{cases}
\label{eq:app_trajectory_reward}
\end{equation}
where $N_\text{min}=2$ is the minimum comparison-group size and $\gamma_d=0.7$ controls density weighting. Responses outside the majority group or without reasoning receive zero trajectory reward. All trajectory rewards are zero when fewer than two eligible passages are available.

\noindent\textbf{Design rationale.}
Reasoning similarity provides a consistency signal beyond final-answer agreement. The minimum group size prevents comparison against a single response, while density weighting accounts for the proportion supporting the majority answer. These signals capture shared reasoning patterns without independently establishing visual correctness.

Trajectory rewards are computed over the original $M$ responses before filtering. The composite reward then determines the highest-reward $G=M-\lfloor M/2\rfloor$ responses retained for the Solver update.

\subsubsection{Adaptive Replay and Regularization}
\label{app:adaptive_replay}

\noindent\textbf{Skill-specific confidence gate.}
Replay admission accounts for the Solver's recent answer agreement within each skill. For skill $s$, $\mathcal H_s$ stores agreement values from its latest 50 dialogue turns, including the current turn. We estimate recent agreement as
\begin{equation}
\bar u_s=
\begin{cases}
0.5, & |\mathcal H_s|<5,\\[2pt]
\displaystyle\frac{1}{|\mathcal H_s|}
\sum_{u\in\mathcal H_s}u, & \text{otherwise}.
\end{cases}
\label{eq:app_skill_agreement}
\end{equation}
A default value of $0.5$ is used until five observations are available. The lower admission threshold is
\begin{equation}
\tau_\text{min}(s)=
\begin{cases}
\min\!\left(0.70,\tau_\text{min}^\text{base}+0.40\right),
& \bar u_s<0.45,\\
\tau_\text{min}^\text{base}, & \text{otherwise},
\end{cases}
\label{eq:app_confidence_threshold}
\end{equation}
where $\tau_\text{min}^\text{base}=0.45$. Thus, skills with low recent agreement receive a stricter lower threshold of $0.70$. The upper threshold remains fixed at $\tau_\text{max}=0.75$.

After warmup, replay admission requires both verification checks to pass and answer agreement to fall within the accepted range,
\begin{equation}
   \rho(x,q,\hat s)=1,\qquad
   \nu(x,q,\hat a)=1,\qquad
   \tau_\text{min}(\hat s)\leq u(x,q)\leq\tau_\text{max},
\label{eq:app_replay_gate}
\end{equation}
where $\hat s$ is the resolved skill and $\nu$ denotes majority-answer verification. These conditions are bypassed during warmup. The adaptive lower bound requires stronger agreement for skills with low recent consistency, while the upper bound excludes highly consensual questions.

\noindent\textbf{Skill-balanced replay.}
Each skill buffer stores up to 50 retained responses and their composite rewards. Every $F$ training steps, we sample one response from each nonempty buffer and skip entries whose Solver prompt matches the current prompt. Each remaining response receives a separate Solver update, with its stored reward used directly as the advantage. This maintains exposure across skills without generating new responses or recomputing rewards.

\noindent\textbf{Adaptive reference regularization.}
For a response assigned to skill $s$, the Solver's regularization coefficient is
\begin{equation}
\beta(s)=
\beta_c\left(1+2b_\text{skill}(s)\right).
\label{eq:app_skill_regularization}
\end{equation}
Both regular and replay updates use the current base coefficient and skill bonus. Under-represented skills therefore receive stronger regularization toward the reference policy.

The base coefficient is adjusted according to the difference between the measured mean KL divergence $\widehat D$ and its target $D_\text{tgt}$,
\begin{equation}
z=
\operatorname{clip}\!\left(
\eta\frac{\widehat D-D_\text{tgt}}
{\max(D_\text{tgt},10^{-8})},
-20,20\right),
\end{equation}
\begin{equation}
\beta_c\leftarrow
\operatorname{clip}\!\left(
\beta_c e^{z},10^{-8},10^2\right),
\label{eq:app_coefficient_adaptation}
\end{equation}
where $\eta=0.08$ and $D_\text{tgt}=0.02$. The coefficient increases when the measured statistic exceeds the target and decreases when it falls below it. Clipping bounds the adjustment and the resulting coefficient. The Proposer adapts its own reference coefficient $\beta_p$ independently using the same rule, without skill scaling.

\subsection{Training Algorithm}
\label{app:training_algorithm}

Algorithm~\ref{alg:main} summarizes the interaction and learning process within one training step of TerraEvo. An under-represented skill guides question generation, while feedback from the Solver shapes subsequent questions through multi-turn Socratic dialogue. Quality supervision and the Proposer reward support selection of the highest-reward question, whose sampled responses are scored to train the Solver. Eligible responses are stored for skill-balanced replay. Every $F$ steps, replay updates are followed by a Proposer update using the selected question's reward,  {updating both roles through self-generated feedback.}

\begin{algorithm}[t]
\caption{One Training Step of TerraEvo}
\label{alg:main}
\begin{algorithmic}[1]
\REQUIRE Step $t$, Solver $\pi_s$, Proposer $\pi_q$, skill tracker, replay buffers, update interval $F$
\STATE Sample image record $x$; initialize feedback $f_0=\varnothing$
\STATE Select $s^\text{tgt}\leftarrow\argmax_{s\in\mathcal S}b_\text{skill}(s)$
       \COMMENT{Eq.~\ref{eq:skillbonus}}
\STATE Fix $\text{force}\leftarrow[b_\text{skill}(s^\text{tgt})>\tau_\text{force}]$
\FOR{$k=1$ to $K_\text{max}$}
  \STATE Generate $q_k$ using $x$, the target skill, and feedback $f_{k-1}$
  \STATE If forced, allow up to $R_\text{max}$ total generation attempts
  \STATE Resolve skill $\hat s_k$ and update the skill window
  \STATE Sample $M$ Solver responses; compute agreement $u_k$ and entropy
  \STATE Update skill agreement history; assess validity and replay eligibility
         \COMMENT{Section~\ref{sec:router}}
  \STATE Compute question reward $r_q^{(k)}$
         \COMMENT{Eq.~\ref{eq:proposerreward}}
  \IF{$u_k\geq\tau_\text{stop}$}
    \STATE \textbf{break}
  \ENDIF
  \STATE Build feedback $f_k$ from majority and minority answers
\ENDFOR
\STATE Select $k^\star=\argmax_{k\in\{1,\dots,K\}} r_q^{(k)}$ over completed turns; set $q^\star=q_{k^\star}$
\STATE Score $q^\star$'s existing responses; retain the highest-reward half
       \COMMENT{Eq.~\ref{eq:compositereward}}
\STATE Store eligible responses and rewards in the corresponding skill buffer
\STATE Update $\pi_s$ with skill-adaptive regularization
       \COMMENT{Eqs.~\ref{eq:solver_loss},~\ref{eq:klbeta}}
\IF{$t\bmod F=0$}
  \FOR{each skill with a non-empty replay buffer}
    \STATE Sample one item; skip if its Solver prompt matches the current prompt
    \STATE Update $\pi_s$ using the stored reward and the item's skill-adaptive coefficient
       \COMMENT{Eq.~\ref{eq:klbeta}}
  \ENDFOR
    \STATE Update $\pi_q$ using the selected Proposer output and reward $r_q^{(k^\star)}$; update baseline $b$
         \COMMENT{Eq.~\ref{eq:reinforce}}
\ENDIF
\end{algorithmic}
\end{algorithm}

\subsection{Analysis}

\subsubsection{Effect of Proposer-Side Skill Guidance}\label{sec:proposer_skill_guidance}

\begin{figure*}[b]
    \centering
    \includegraphics[width=\linewidth]
        {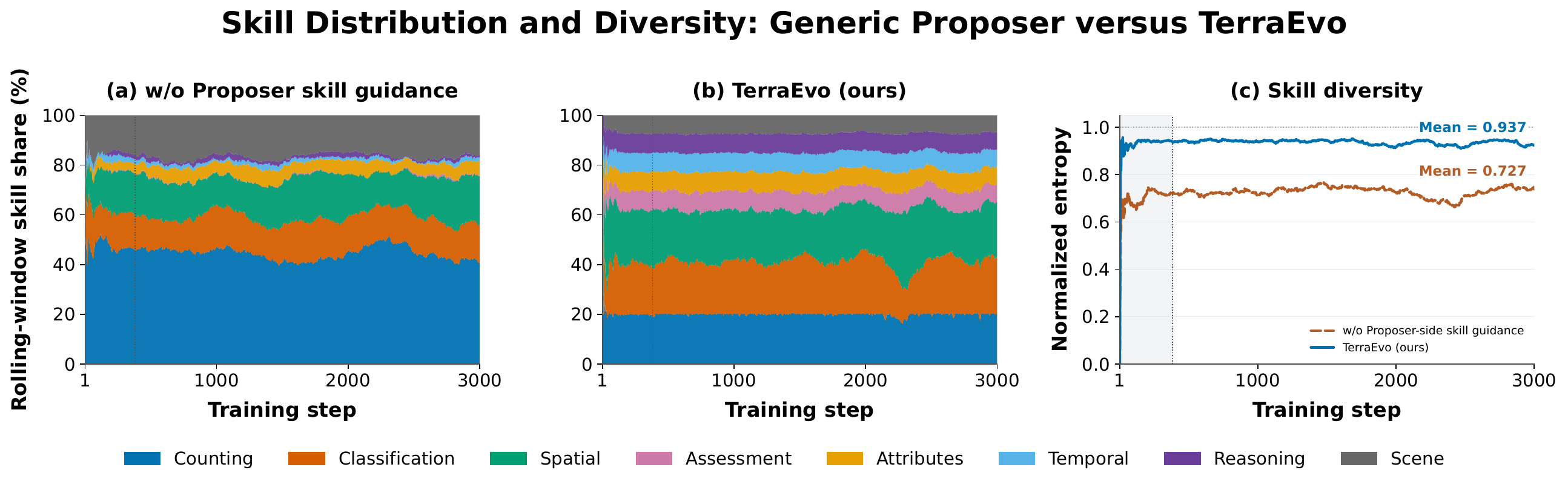}
    \caption{Effect of generic Proposer without skill guidance on question
    diversity. (a) and (b) show skill proportions in a
    rolling window. (c) compares
    normalized skill entropy, where higher values indicate
    more even coverage. }
    \label{fig:generic_vs_terraevo_diversity}
\end{figure*}

Figure~\ref{fig:generic_vs_terraevo_diversity} compares TerraEvo with a generic Proposer without skill guidance. Removing skill guidance reduces GeoBench-VLM accuracy from $43.6\%$ to $41.8\%$ and leads to a more uneven question distribution. Across steps 400--3{,}000, the generic Proposer achieves a mean normalized skill entropy of $0.727$, compared with $0.937$ for TerraEvo. Its questions are dominated by counting, with limited coverage of assessment, temporal, and reasoning skills. In contrast, TerraEvo sustains broader, more balanced coverage across all eight skills.

\noindent{\textbf{Training progress.}}

{We evaluate checkpoints saved during a TerraEvo run (Qwen3-VL-4B-Instruct) on the same GeoBench-VLM questions. Average accuracy rises from 41.44\% at step 1,000 to 42.42\% at step 1,500, 43.03\% at step 2,000, 43.23\% at step 2,500, and 43.60\% at step 3,000.}

{Other results cover the Proposer. Figure~\ref{fig:generic_vs_terraevo_diversity} shows broader skill coverage, and the human evaluation in Appendix~A.5 shows more valid questions than both baselines. Freezing the Proposer lowers accuracy from 43.6\% to 42.6\%, and removing Solver-conditioned follow-ups lowers it to 42.1\%. These results support adapting the Proposer and using Solver feedback.} 

{These measures cover different things. Checkpoint scores track the Solver, skill entropy tracks the balance of question types, and the human evaluation checks question validity on sampled training questions. Together they support better Solver performance and useful question generation. They do not show directly that questions become harder or more informative at every stage.}

\begin{figure*}[t]
    \centering
    \includegraphics[width=\linewidth]
        {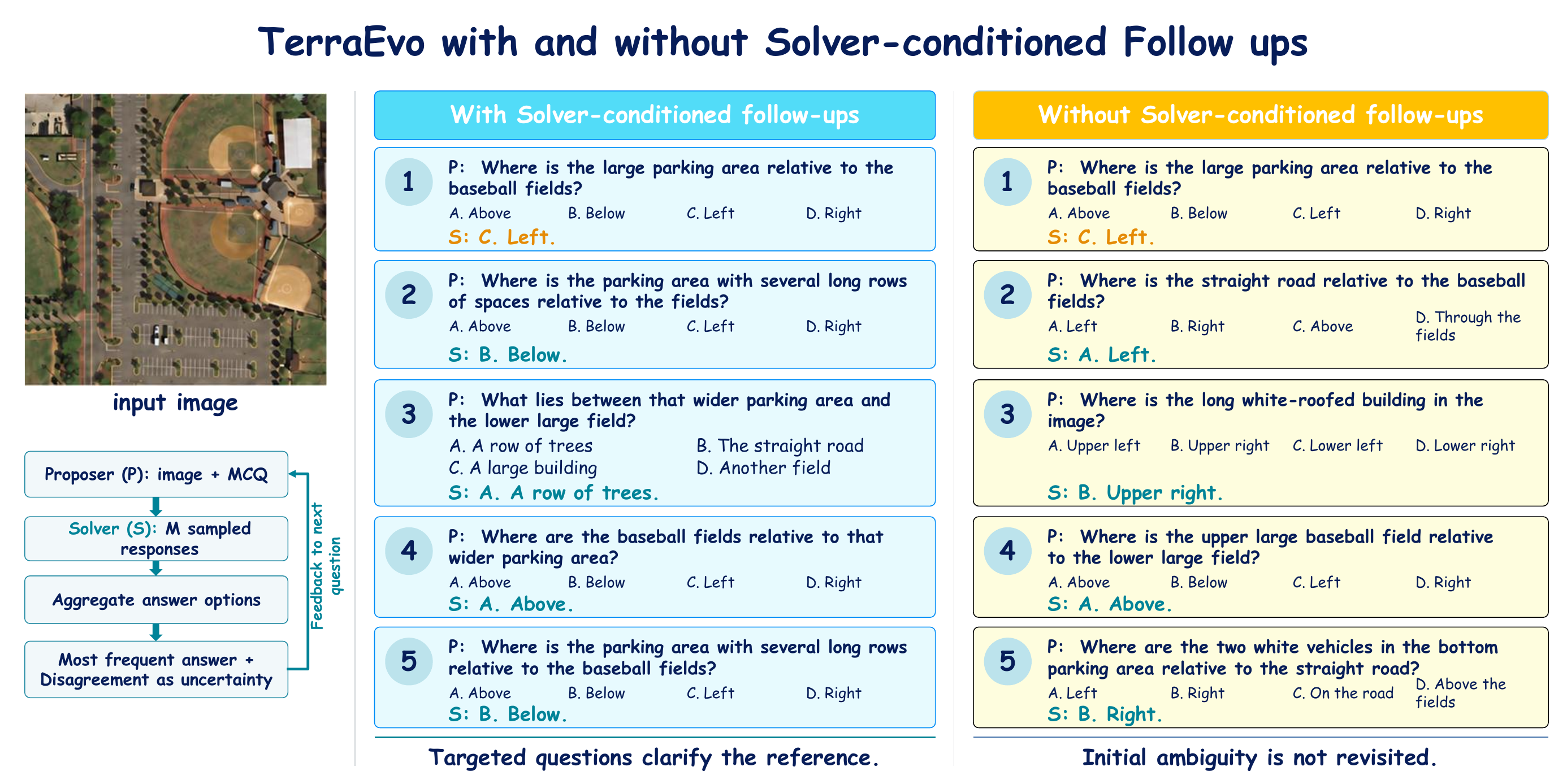}
    \caption{\textbf{Illustrative comparison of spatial skill question generation with and without Solver-conditioned follow-ups.} With conditioning (left), the Proposer uses Solver feedback to clarify which parking area the question refers to and check its spatial relation to the fields. Without conditioning (right), subsequent questions address other spatial relations, leaving the initial ambiguity unresolved.}
    \label{fig:Socrative_example}
\end{figure*}

\begin{figure*}[t]
    \centering
    \includegraphics[width=\linewidth]
        {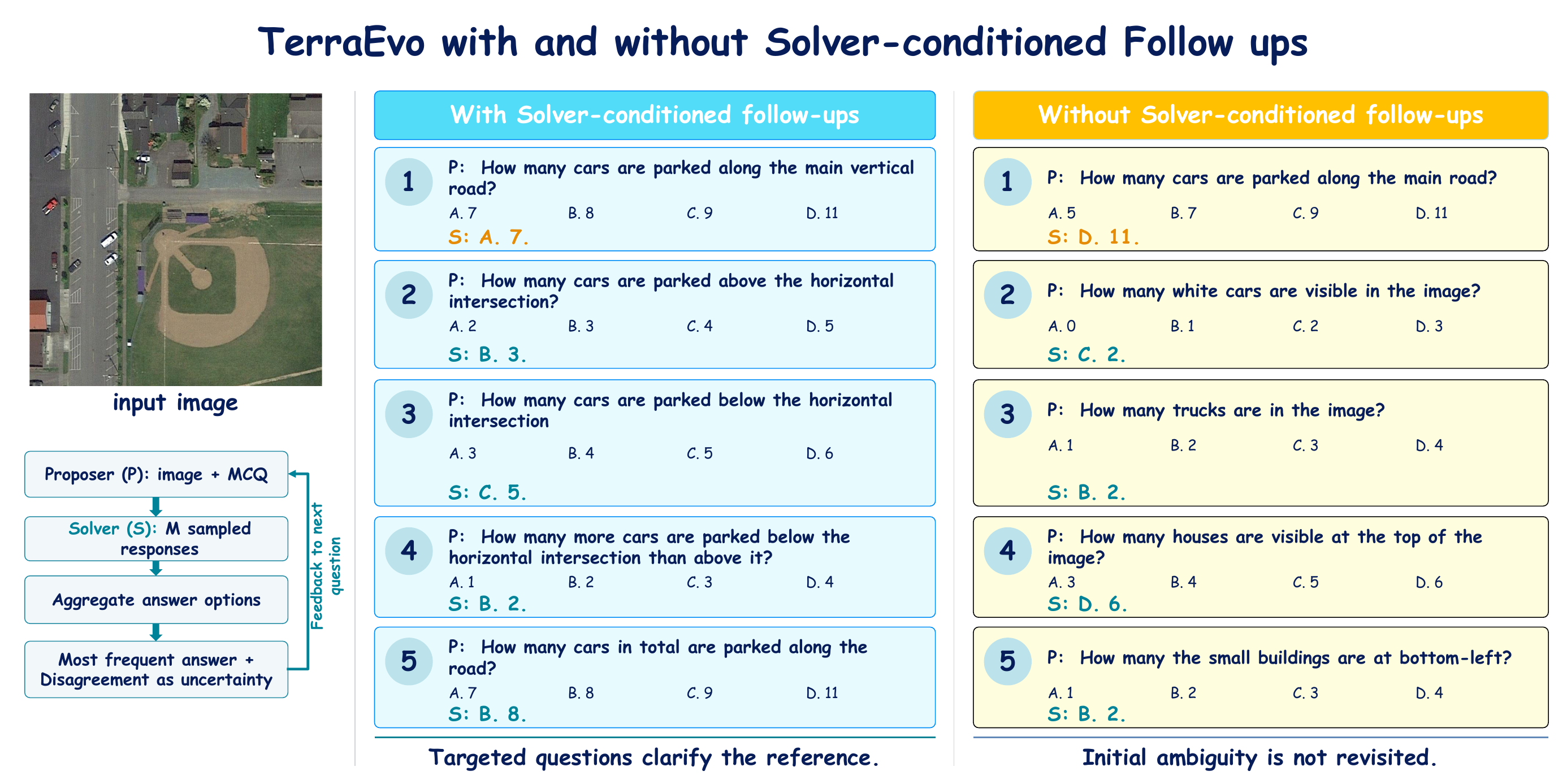}
    \caption{\textbf{Illustrative comparison of counting-skill question generation with and without Solver-conditioned follow-ups.} With conditioning (left), the Proposer uses Solver feedback to isolate where the initial disagreement comes from and reconcile the sub-counts into a corrected total. Without conditioning (right), subsequent questions address other scene attributes, leaving the initial miscount uncorrected.}
    \label{fig:Socrative_example2}
\end{figure*}

\subsubsection{Skill-Targeted Socratic Follow-ups} \label{sec:spatial_example}
TerraEvo selects the most under-represented skill (\S\ref{sec:tracker}) and directs the Proposer to generate questions within that category. Figure~\ref{fig:Socrative_example} illustrates this interaction for spatial relations. With Solver-conditioned feedback (left), each follow-up drills deeper into the object introduced by the previous turn rather than moving on, progressively narrowing a broad initial reference into one the Solver can answer precisely. Without this feedback (right), each question targets a different object in the scene, so nothing raised in an earlier turn is ever revisited or further localized. Similarly, Figure~\ref{fig:Socrative_example2} shows an analogous example for counting: Solver-conditioned feedback (left) isolates the source of disagreement and reconciles it into a corrected count, while questioning without this feedback (right) drifts to unrelated scene attributes and leaves the miscount uncorrected.



\subsection{Quality Audit of Self-Generated Training Data}
\paragraph{Metrics.}
\emph{Answer correct}: the Solver's final answer matches the answer verified by a human judge.
\emph{Valid question}: the generated question is well-posed, unambiguous, and has a single defensible answer.
\emph{Responses agree}: independent Solver responses to the same question describe the same visible content.
\emph{No unsupported reasoning detected}: no response describes content that contradicts the other responses or refers to an image that was not provided.
\emph{Reasoning consistent with answer}: the reasoning leads to the final answer given in the response.

{Response agreement here measures whether responses describe the same visible content. It differs from the answer agreement used in training, which depends on how many Solver responses give the same answer. Neither measure shows that an answer is correct, because several responses can make the same visual mistake.}

\begin{table}[t]
  \centering
   \caption{{Quality evaluation of 100 randomly sampled TerraEvo training questions and their Solver responses from the 3K training steps. $^{\dagger}$Answer correctness is verified by a human judge. All other metrics in this table are assessed by an external model. $^{*}$Computed at the response level.}}
  \label{tab:audit}
  \begin{tabular}{lc}
    \toprule
    Metric & Rate (\%) \\
    \midrule
    Answer correct$^{\dagger}$                     & 76 \\
    Valid question                                 & 77 \\
    Responses to the same question agree           & 93 \\
    No unsupported reasoning detected              & 82 \\
    Reasoning consistent with final answer$^{*}$   & 88 \\
    \bottomrule
  \end{tabular}
\end{table}

\paragraph{Results.}
As shown in Table~\ref{tab:audit}, $77\%$ of generated questions are valid, and a human judge verifies that the Solver answers $76\%$ of the questions correctly. The responses also exhibit substantial internal consistency such that responses to the same question agree for $93\%$ of questions, no unsupported reasoning is detected for $82\%$ of questions, and $88\%$ of individual responses give reasoning consistent with their own final answer.

\noindent{\textbf{Comparison with baseline methods.}}

{We evaluated 100 randomly sampled training questions from each of TerraEvo, TerraEvo without the question-validity check (the ablation in Table~\ref{tab:t1_ablation}), naive self-play, and EvoLMM. All four were judged by the same human judge with the same criteria, and all use Qwen3-VL-4B-Instruct. TerraEvo has 77\% valid questions and 76\% correct answers. Without the question-validity check, these drop to 53\% and 59\%. Naive self-play has 47\% and 52\%, and EvoLMM has 51\% and 49\%. The sampled supervision from TerraEvo therefore has fewer invalid questions and fewer incorrect answers than both baselines, and the question-validity check reduces flawed supervision.}

{Separately, Table~\ref{tab:audit} shows high internal consistency for TerraEvo. An external model finds that responses agree on 93\% of questions, that 82\% of questions have no unsupported reasoning, and that 88\% of individual responses have reasoning consistent with their own final answer. These measures do not show visual correctness.}

{Removing question validation lowers GeoBench-VLM accuracy from 43.6\% to 41.8\% (Table~\ref{tab:t1_ablation}), which supports its contribution to final performance. The reward ablations support the composite learning signal. Together with the human evaluation, these results support cleaner supervision from the full framework. The checkpoint analysis in Appendix~\ref{sec:proposer_skill_guidance} shows further improvement of the Solver during training.}

{These results are indirect evidence about shared-error amplification. They do not track whether individual shared errors become more frequent. The checks use the Solver itself, so shared mistakes can still pass them. The checks are therefore safeguards against unreliable supervision, not guarantees. Human judgments are used only to audit the generated data and never as training rewards or labels.}

\subsection{Detailed Comparison on Five Challenging RS Benchmarks}
\label{sec:detailed_pertask}

Detailed per-task results for each benchmark are shown in Tables ~\ref{tab:geobenchvlm_full} ,  ~\ref{tab:lhrsbench_full}, ~\ref{tab:mmerealworldrs_full},  ~\ref{tab:xhrbench_full}, and ~\ref{tab:xlrsbench_full} for GeoBench-VLM \citep{danish2025geobench}, LHRS-Bench \citep{muhtar2024lhrs}, MME-RealWorld-RS \citep{zhang2025mme}, RSHR-Bench \citep{dang2025benchmark}, and XLRS-Bench \citep{wang2025xlrs}, respectively. Overall, \textbf{TerraEvo} (Ours) method achieves the best average score across all five benchmarks ($54.2\%$) compared to general-purpose and specialized remote-sensing MLLMs.

\begin{table}[H]
\centering
\caption{Per-task zero-shot accuracy (\%) on GeoBench-VLM for closed-source, open-source, and remote-sensing MLLMs, compared against our self-evolving framework. Here AC = Aircraft Classification, BC = Building Counting, CC = Crop Classification, DC = Disaster Classification, FRA =  Fire Risk Assessment, GAC = General Aircraft Counting, GVC = General Vehicle Counting, LUC = Land Use Classification, MDC = Marine Debris Counting, ScC = Scene Classification, ShC = Ship Classification, SAC = Specific Aircraft
Counting, SVC = Specific Vehicle Counting, SR = Spatial Relationship, THA = Tree Health Assessment, TC = Trees Counting, WBC = Water Bodies Counting, Avg = Average (unweighted mean over all 17 tasks). Bold indicates the best result in each column, including ties.}
\label{tab:geobenchvlm_full}
\scalebox{0.68}{
\begin{tabular}{@{}l cccccccccccccccccc@{}}
\toprule
\textbf{Model} & \textbf{AC} & \textbf{BC} & \textbf{CC} & \textbf{DC} & \textbf{FRA} & \textbf{GAC} & \textbf{GVC} & \textbf{LUC} & \textbf{MDC} & \textbf{ScC} & \textbf{ShC} & \textbf{SAC} & \textbf{SVC} & \textbf{SR} & \textbf{THA} & \textbf{TC} & \textbf{WBC} & \textbf{Avg} \\
\midrule
\multicolumn{19}{l}{\textcolor{headertext}{\textit{\textbf{Closed-Source MLLMs}}}} \\
\rowcolor{closedrow}
GPT-4o   ~\citep{hurst2024gpt}   & \textbf{64.0} & 28.2 & 23.6 & \textbf{61.7} & 20.0 & 36.0 & 13.3 & 62.7 & 16.0 & 85.8 & 56.0 & 32.1 & 25.9 & \textbf{74.7} & 13.4 & 29.4 & 56.5 & 41.1 \\
\rowcolor{closedrow}
GPT-5   ~\citep{singh2025openai}   & 53.0 & 35.3 & 23.6 & 61.2 & 16.7 & 37.0 & 16.0 & \textbf{66.6} & 17.0 & 87.2 & \textbf{69.6} & 32.1 & 24.6 & 70.2 & 28.7 & 27.1 & 60.0 & 42.7 \\
\midrule
\multicolumn{19}{l}{\textcolor{headertext}{\textit{\textbf{Open-Source MLLMs}}}} \\
\rowcolor{openrow}
InternVL2.5-8B \citep{chen2024expanding} & 47.0 & 24.7 & 25.4 & 50.7 & 20.0 & 41.0 & 23.3 & 53.7 & 27.0 & 80.0 & 29.9 & 34.3 & 34.8 & 67.2 & 7.0 & 22.4 & 52.9 & 37.7 \\
\rowcolor{openrow}
InternVL3.5-8B \citep{wang2025internvl3} & 47.0 & 24.1 & 18.2 & 38.3 & 18.3 & \textbf{53.0} & 38.7 & 50.0 & 37.0 & \textbf{88.4} & 31.9 & 30.7 & 33.0 & 33.7 & 17.8 & 29.4 & 55.3 & 37.9 \\
\rowcolor{openrow}
InternVL3-8B \citep{zhu2025internvl3} & 45.0 & 24.7 & 27.3 & 46.7 & 19.2 & 39.0 & 38.7 & 55.1 & 47.0 & 79.5 & 36.7 & 36.4 & 35.7 & 64.4 & 14.6 & 29.4 & 47.1 & 40.4 \\
\rowcolor{openrow}
LLaVA1.5-7B \citep{liu2024improved} & 44.0 & 24.1 & 20.0 & 38.3 & 21.7 & 23.0 & 12.0 & 49.3 & 16.0 & 70.4 & 27.5 & 17.1 & 16.5 & 47.9 & 16.6 & 23.5 & 32.9 & 29.5 \\
\rowcolor{openrow}
LLaVA-OneVision-7B \citep{li2024llava} & 53.0 & 21.2 & 23.6 & 44.9 & 18.3 & 27.0 & 30.0 & 55.9 & 30.0 & 82.7 & 42.0 & 23.6 & 26.3 & 66.7 & 8.9 & 27.1 & 38.8 & 36.5 \\
\rowcolor{openrow}
Qwen2.5-VL-3B \citep{bai2025qwen2} & 45.0 & 24.7 & 16.4 & 47.1 & 20.8 & 24.0 & 31.3 & 44.1 & 40.0 & 70.6 & 31.9 & 25.0 & 31.2 & 63.1 & 15.3 & 28.2 & 60.0 & 36.4 \\
\rowcolor{openrow}
Qwen2.5-VL-7B \citep{bai2025qwen2} & 56.0 & \textbf{37.6} & 20.0 & 40.1 & 16.7 & 40.0 & \textbf{44.0} & 54.1 & 41.0 & 80.2 & 39.6 & 26.4 & 33.9 & 68.5 & 24.2 & 24.7 & 62.4 & 41.7 \\
\rowcolor{openrow}
Qwen3-VL-4B \citep{bai2025qwen3} & 48.0 & 25.9 & 21.8 & 56.0 & 24.2 & 41.0 & 20.7 & 57.3 & 24.0 & 79.3 & 45.9 & 28.6 & 26.3 & 73.4 & 12.1 & 21.2 & 62.4 & 39.3 \\
\rowcolor{openrow}
Qwen3-VL-8B \citep{bai2025qwen3} & 50.0 & 27.7 & 20.0 & 52.4 & 25.8 & 49.0 & 37.3 & 58.3 & 35.0 & 81.2 & 43.5 & 40.7 & 28.1 & 71.7 & 14.0 & 20.0 & \textbf{63.5} & 42.2 \\
\midrule
\multicolumn{19}{l}{\textcolor{headertext}{\textit{\textbf{Domain-Specific Remote Sensing MLLMs}}}} \\
\rowcolor{rsrow}
GeoChat \citep{kuckreja2024geochat} & 20.0 & 17.1 & 14.5 & 26.0 & 17.5 & 24.0 & 13.3 & 19.3 & 20.0 & 22.4 & 17.4 & 18.6 & 20.5 & 25.5 & 17.2 & 20.0 & 17.6 & 19.5 \\
\rowcolor{rsrow}
EarthDial \citep{soni2025earthdial} & 36.0 & 20.6 & \textbf{29.1} & 18.1 & 17.5 & 29.0 & 18.0 & 56.3 & 14.0 & 77.3 & 22.7 & 27.9 & 28.1 & 70.6 & 14.0 & 24.7 & 45.9 & 32.3 \\
\rowcolor{rsrow}
VHM \citep{pang2025vhm} & 46.0 & 20.0 & 20.0 & 38.3 & \textbf{28.3} & 18.0 & 13.3 & 60.5 & 27.0 & 83.4 & 29.5 & 23.6 & 19.2 & 63.3 & 11.5 & 22.4 & 48.2 & 33.7 \\
\rowcolor{rsrow}
GeoLLaVA-8K \citep{wang2026geollava} & 28.0 & 21.2 & 25.4 & 21.6 & 24.2 & 33.0 & 36.7 & 23.2 & \textbf{51.0} & 30.4 & 21.3 & 40.7 & {37.5} & 26.2 & \textbf{32.5} & \textbf{30.6} & 22.4 & 29.7 \\
\rowcolor{rsrow}
ZoomEarth \citep{liu2026zoomearth} & 42.0 & 17.1 & 23.6 & 40.5 & 15.8 & 29.0 & 29.3 & 39.3 & 24.0 & 68.2 & 31.4 & 28.6 & 27.7 & 52.4 & 15.3 & 25.9 & 23.5 & 31.4 \\
\rowcolor{rsrow}
Geoeyes \citep{wang2026geoeyes} & 38.0 & 25.3 & \textbf{29.1} & 35.2 & 14.2 & 33.0 & 22.7 & 51.5 & 35.0 & 80.5 & 30.9 & 30.0 & 28.1 & 55.1 & 19.1 & 21.2 & 56.5 & 35.6 \\
\rowcolor{rsrow}
GeoVista \citep{zhu2026geovista} & 51.0 & 22.3 & 23.6 & 34.8 & 15.8 & 46.5 & 19.1 & 53.7 & 47.8 & 85.3 & 35.3 & 27.1 & 26.1 & 65.7 & 26.1 & 21.2 & 51.8 & 38.4 \\
\midrule
\multicolumn{19}{l}{\textcolor{headertext}{\textit{\textbf{Self-Evolving}}}} \\
\rowcolor{oursrow}
\textbf{TerraEvo (Ours)}  & 49.0 & 26.5 & 23.6 & 58.6 & 20.0 & \textbf{53.0} & 34.7 & 58.5 & 31.0 & 80.0 & 46.4 & \textbf{42.9} & \textbf{38.8} & 71.5 & 18.5 & \textbf{30.6} & 57.6 & \textbf{43.6} \\
\bottomrule
\end{tabular}
}
\end{table}

\begin{table}[H]
\centering
\caption{LHRS-Bench per-class accuracy (\%) for closed-source, open-source, and remote-sensing MLLMs. Bold indicates the best result in each column, including ties.}
\label{tab:lhrsbench_full}
\scalebox{0.68}{
\begin{tabular}{@{}l cccccccccccc@{}}
\toprule
\textbf{Model} & \textbf{Identity} & \textbf{Color} & \textbf{Orientation} & \textbf{Shape} & \textbf{Quantity} & \textbf{Area} & \textbf{Distance} & \textbf{Resolution} & \textbf{Modality} & \textbf{Location} & \textbf{Reasoning} & \textbf{Average} \\
\midrule
\multicolumn{13}{l}{\textcolor{headertext}{\textit{\textbf{Closed-Source MLLMs}}}} \\
\rowcolor{closedrow}
GPT-4o ~\citep{hurst2024gpt}  & 67.8 & 61.1 & 41.0 & 81.1 & 41.6 & 69.3 & 36.4 & \textbf{90.5} & 95.7 & 66.7 & \textbf{84.8} & 66.9 \\
\rowcolor{closedrow}
GPT-5 ~\citep{singh2025openai}  & \textbf{77.4} & 77.0 & \textbf{64.1} & 86.5 & \textbf{60.6} & 73.3 & 40.9 & 76.2 & \textbf{100.0} & 77.5 & 82.6 & \textbf{74.2} \\
\midrule
\multicolumn{13}{l}{\textcolor{headertext}{\textit{\textbf{Open-Source MLLMs}}}} \\
\rowcolor{openrow}
InternVL2.5-8B \citep{chen2024expanding} & 70.3 & 77.0 & 28.2 & 75.7 & 51.1 & 68.0 & 59.1 & 57.1 & 34.8 & 71.6 & 82.6 & 61.4 \\
\rowcolor{openrow}
InternVL3.5-8B \citep{wang2025internvl3} & 71.8 & 71.7 & 33.3 & 73.0 & 53.3 & 69.3 & 50.0 & 42.9 & 26.1 & 79.4 & 80.4 & 59.2 \\
\rowcolor{openrow}
InternVL3-8B \citep{zhu2025internvl3} & 72.4 & 73.5 & 38.5 & 73.0 & 56.9 & 72.0 & 59.1 & 52.4 & 26.1 & 76.5 & 80.4 & 61.9 \\
\rowcolor{openrow}
LLaVA1.5-7B \citep{liu2024improved} & 52.8 & 48.7 & 20.5 & 59.5 & 35.0 & 44.0 & 40.9 & 14.3 & 13.0 & 58.3 & 76.1 & 42.1 \\
\rowcolor{openrow}
LLaVA-OneVision-7B \citep{li2024llava} & 72.1 & 69.9 & 43.6 & 75.7 & 58.4 & 66.7 & 45.5 & 9.5 & 95.7 & 75.5 & 80.4 & 63.0 \\
\rowcolor{openrow}
Qwen2.5-VL-3B \citep{bai2025qwen2} & 68.0 & 74.3 & 25.6 & 81.1 & 41.6 & 62.7 & \textbf{68.2} & 52.4 & 47.8 & 74.0 & 78.3 & 61.3 \\
\rowcolor{openrow}
Qwen2.5-VL-7B \citep{bai2025qwen2} & 71.0 & 70.8 & 38.5 & 83.8 & 47.5 & 73.3 & 54.5 & 4.8 & 43.5 & 76.0 & \textbf{84.8} & 58.9 \\
\rowcolor{openrow}
Qwen3-VL-4B \citep{bai2025qwen3} & 74.6 & \textbf{79.7} & 28.2 & 86.5 & 49.6 & \textbf{78.7} & 50.0 & 42.9 & 47.8 & 82.8 & \textbf{84.8} & 64.1 \\
\rowcolor{openrow}
Qwen3-VL-8B \citep{bai2025qwen3} & 74.8 & \textbf{79.7} & 30.8 & 81.1 & 55.5 & 69.3 & 50.0 & 38.1 & 43.5 & 80.9 & 82.6 & 62.4 \\
\midrule
\multicolumn{13}{l}{\textcolor{headertext}{\textit{\textbf{Domain-Specific Remote Sensing MLLMs}}}} \\
\rowcolor{rsrow}
GeoChat \citep{kuckreja2024geochat} & 39.3 & 35.4 & 25.6 & 56.8 & 27.0 & 42.7 & 27.3 & 4.8 & 0.0 & 41.7 & 41.3 & 31.1 \\
\rowcolor{rsrow}
EarthDial \citep{soni2025earthdial} & 61.2 & 60.2 & 25.6 & 64.9 & 46.7 & 61.3 & 40.9 & 38.1 & 26.1 & 69.6 & 69.6 & 51.3 \\
\rowcolor{rsrow}
VHM \citep{pang2025vhm} & 54.4 & 53.1 & 28.2 & 73.0 & 40.1 & 53.3 & 22.7 & 9.5 & 26.1 & 57.8 & 78.3 & 45.1 \\
\rowcolor{rsrow}
GeoLLaVA-8K \citep{wang2026geollava} & 37.1 & 31.9 & 25.6 & 62.2 & 34.3 & 28.0 & 22.7 & 9.5 & 73.9 & 38.2 & 41.3 & 36.8 \\
\rowcolor{rsrow}
ZoomEarth \citep{liu2026zoomearth} & 51.9 & 60.2 & 15.4 & 54.0 & 44.5 & 60.0 & 45.5 & 52.4 & 30.4 & 48.5 & 58.7 & 47.4 \\
\rowcolor{rsrow}
Geoeyes \citep{wang2026geoeyes} & 71.9 & 72.6 & 46.1 & 70.3 & 53.3 & 70.7 & 59.1 & 38.1 & 39.1 & 76.5 & 82.6 & 61.8 \\
\rowcolor{rsrow}
GeoVista \citep{zhu2026geovista} & 66.4 & 65.5 & 38.5 & 70.3 & 46.0 & 69.3 & 36.4 & 38.1 & 26.1 & 72.5 & 80.4 & 55.4 \\
\midrule
\multicolumn{13}{l}{\textcolor{headertext}{\textit{\textbf{Self-Evolving}}}} \\
\rowcolor{oursrow}
\textbf{TerraEvo (Ours)}  & 76.8 & 78.8 & 33.3 & \textbf{89.2} & 54.0 & 76.0 & 54.5 & 38.1 & 56.5 & \textbf{84.8} & \textbf{84.8} & {66.1} \\
\bottomrule
\end{tabular}
}
\end{table}

\begin{table}[H]
\centering
\caption{MME-RealWorld-RS per-category accuracy (\%). Mean is the unweighted average over the three categories. Bold indicates the best result in each column, including ties.}
\label{tab:mmerealworldrs_full}
\scalebox{1.0}{
\begin{tabular}{@{}l cccc@{}}
\toprule
\textbf{Model} & \textbf{Position} & \textbf{Color} & \textbf{Count} & \textbf{Mean} \\
\midrule
\multicolumn{5}{l}{\textcolor{headertext}{\textit{\textbf{Closed-Source MLLMs}}}} \\
\rowcolor{closedrow}
GPT-4o ~\citep{hurst2024gpt} & 64.8 & 53.5 & 30.9 & 49.7 \\
\rowcolor{closedrow}
GPT-5  ~\citep{singh2025openai} & 70.2 & 61.5 & 30.9 & 54.2 \\
\midrule
\multicolumn{5}{l}{\textcolor{headertext}{\textit{\textbf{Open-Source MLLMs}}}} \\
\rowcolor{openrow}
InternVL2.5-8B & 57.8 & 56.7 & 27.1 & 47.2 \\
\rowcolor{openrow}
InternVL3.5-8B & 64.3 & 53.7 & 24.6 & 47.5 \\
\rowcolor{openrow}
InternVL3-8B & 66.7 & 62.8 & 23.2 & 50.9 \\
\rowcolor{openrow}
LLaVA1.5-7B & 26.3 & 23.4 & 16.9 & 22.2 \\
\rowcolor{openrow}
LLaVA-OneVision-7B & 55.4 & 57.0 & \textbf{35.2} & 49.2 \\
\rowcolor{openrow}
Qwen2.5-VL-3B & 47.7 & 34.2 & 9.6 & 30.5 \\
\rowcolor{openrow}
Qwen2.5-VL-7B & 62.2 & 39.4 & 17.6 & 39.7 \\
\rowcolor{openrow}
Qwen3-VL-4B & 73.0 & 64.0 & 16.6 & 51.2 \\
\rowcolor{openrow}
Qwen3-VL-8B & 74.5 & \textbf{68.3} & 28.5 & \textbf{57.1} \\
\midrule
\multicolumn{5}{l}{\textcolor{headertext}{\textit{\textbf{Domain-Specific Remote Sensing MLLMs}}}} \\
\rowcolor{rsrow}
GeoChat & 25.7 & 26.5 & 31.6 & 27.9 \\
\rowcolor{rsrow}
EarthDial & 39.8 & 18.2 & 21.9 & 26.6 \\
\rowcolor{rsrow}
VHM & 29.4 & 22.9 & 16.3 & 22.9 \\
\rowcolor{rsrow}
GeoLLaVA-8K & 28.0 & 33.6 & 22.3 & 28.0 \\
\rowcolor{rsrow}
ZoomEarth & 44.0 & 39.9 & 30.8 & 38.2 \\
\rowcolor{rsrow}
Geoeyes & 55.1 & 50.6 & 24.8 & 43.5 \\
\rowcolor{rsrow}
GeoVista & 65.2 & 61.1 & 23.0 & 49.8 \\
\midrule
\multicolumn{5}{l}{\textcolor{headertext}{\textit{\textbf{Self-Evolving}}}} \\
\rowcolor{oursrow}
\textbf{TerraEvo (Ours)}  & \textbf{75.5} & 67.1 & 25.1 & 55.9 \\
\bottomrule
\end{tabular}
}
\end{table}

\begin{table}[H]
\centering
\caption{RSHR-Bench per-category accuracy (\%) across Perception, Reasoning, and Multi-turn tasks.
Perception: COL = Color, SHP = Shape, DET = Detection, OC = Object Classification, REL = Object Spatial Relationship, OGD = Object Grounding, RG = Regional Grounding, OCN = Object Counting, RCN = Regional Counting.
Reasoning: AD = Anomaly Detection, FP = Future Prediction, MRJC = Multi-region Joint Contrast, MRJCS = Multi-region Joint Contrast (single-image), OSJ = Object State Judgment.
Multi-turn: MAD = Anomaly, MTFP = Future Prediction, MOSJ = Object State Judgment.
Avg.\ denotes the unweighted mean within each group; Final Avg.\ denotes the unweighted mean of the three group averages. Bold indicates the best result in each column, including ties.}
\label{tab:xhrbench_full}
\scalebox{0.58}{
\begin{tabular}{@{}l*{21}{c}@{}}
\toprule
& \multicolumn{10}{c}{\textbf{Perception}}
& \multicolumn{6}{c}{\textbf{Reasoning}}
& \multicolumn{4}{c}{\textbf{Multi-turn}}
& \\
\cmidrule(lr){2-11}
\cmidrule(lr){12-17}
\cmidrule(lr){18-21}
\textbf{Model}
& \textbf{COL} & \textbf{SHP} & \textbf{DET}
& \textbf{OC} & \textbf{REL} & \textbf{OGD}
& \textbf{RG} & \textbf{OCN} & \textbf{RCN} & \textbf{Avg.}
& \textbf{AD} & \textbf{FP} & \textbf{MRJC}
& \textbf{MRJCS} & \textbf{OSJ} & \textbf{Avg.}
& \textbf{MAD} & \textbf{MTFP} & \textbf{MOSJ} & \textbf{Avg.}
& \textbf{Final Avg.} \\
\midrule

\multicolumn{22}{l}{\textcolor{headertext}{\textit{\textbf{Closed-Source MLLMs}}}} \\
\rowcolor{closedrow}
GPT-4o ~\citep{hurst2024gpt} & 46.5 & 21.0 & 32.0 & 30.5 & 39.5 & 31.0 & 28.6 & 22.0 & 34.0 & 31.7 & 66.0 & 48.0 & 50.0 & 42.0 & 72.0 & 55.6 & 75.0 & 66.7 & 81.1 & 74.3 & 53.9 \\
\rowcolor{closedrow}
\rowcolor{closedrow}
GPT-5 ~\citep{singh2025openai} & 54.5 & 19.0 & 31.0 & 33.5 & 32.5 & 37.5 & 41.4 & 20.5 & 43.0 & 34.8 & 78.0 & 34.0 & 50.0 & 40.0 & 66.0 & 53.6 & 70.0 & 71.3 & 84.1 & 75.1 & 54.5 \\

\midrule

\multicolumn{22}{l}{\textcolor{headertext}{\textit{\textbf{Open-Source MLLMs}}}} \\
\rowcolor{openrow}
InternVL2.5-8B \citep{chen2024expanding} & 58.5 & 21.0 & 21.0 & 21.5 & 49.0 & 30.5 & 21.4 & 17.0 & 41.0 & 31.2 & 66.0 & 54.0 & 60.0 & 46.0 & 58.0 & 56.8 & 80.0 & 67.3 & 76.5 & 74.6 & 54.2 \\
\rowcolor{openrow}
InternVL3.5-8B \citep{wang2025internvl3} & 48.0 & 21.0 & 36.0 & 43.0 & 21.0 & 34.5 & 35.7 & 28.0 & 36.0 & 33.7 & 62.0 & 54.0 & 40.0 & 34.0 & 62.0 & 50.4 & 75.0 & 65.3 & 77.3 & 72.5 & 52.2 \\
\rowcolor{openrow}
InternVL3-8B \citep{zhu2025internvl3} & 48.0 & 22.0 & 26.0 & 53.0 & 39.0 & 20.0 & 27.1 & 20.5 & 30.0 & 31.7 & 64.0 & 44.0 & 30.0 & 30.0 & 50.0 & 43.6 & 66.7 & 68.7 & 80.3 & 71.9 & 49.1 \\
\rowcolor{openrow}
LLaVA1.5-7B \citep{liu2024improved} & 25.0 & 24.0 & 25.0 & 26.0 & 25.0 & 25.0 & 22.9 & 25.0 & 25.0 & 24.8 & 24.0 & 24.0 & 35.0 & 34.0 & 22.0 & 27.8 & 25.0 & 24.7 & 48.5 & 32.7 & 28.4 \\
\rowcolor{openrow}
LLaVA-OneVision-7B \citep{li2024llava} & 49.5 & 24.0 & 26.0 & 29.5 & 46.5 & 26.0 & 24.3 & 21.0 & 35.0 & 31.3 & 56.0 & 42.0 & 45.0 & 44.0 & 52.0 & 47.8 & 65.0 & 59.3 & 70.5 & 64.9 & 48.0 \\
\rowcolor{openrow}
Qwen2.5-VL-3B \citep{bai2025qwen2} & 41.5 & 22.0 & 26.0 & 27.0 & 46.5 & 25.0 & 25.7 & 21.0 & 38.0 & 30.3 & 66.0 & 50.0 & 55.0 & 32.0 & 44.0 & 49.4 & 71.7 & 64.0 & 51.5 & 62.4 & 47.4 \\
\rowcolor{openrow}
Qwen2.5-VL-7B \citep{bai2025qwen2} & 46.5 & 22.0 & 30.0 & 36.0 & 50.0 & 26.5 & 28.6 & 20.0 & 30.0 & 32.2 & 70.0 & 32.0 & 55.0 & 36.0 & 58.0 & 50.2 & 65.0 & 65.3 & 69.7 & 66.7 & 49.7 \\
\rowcolor{openrow}
Qwen3-VL-4B \citep{bai2025qwen3} & 49.5 & 27.0 & 21.0 & 34.5 & 48.5 & 35.0 & 44.3 & 19.0 & 41.0 & 35.5 & 78.0 & 40.0 & 50.0 & 40.0 & 66.0 & 54.8 & 68.3 & 64.7 & 84.1 & 72.4 & 54.2 \\
\rowcolor{openrow}
Qwen3-VL-8B \citep{bai2025qwen3} & 53.5 & 23.0 & 24.0 & 33.5 & 45.0 & 44.0 & 48.6 & 18.5 & 36.0 & 36.2 & 76.0 & 48.0 & 50.0 & 32.0 & 62.0 & 53.6 & 66.7 & 66.7 & 81.1 & 71.5 & 53.8 \\
\midrule

\multicolumn{22}{l}{\textcolor{headertext}{\textit{\textbf{Domain-Specific Remote Sensing MLLMs}}}} \\
\rowcolor{rsrow}
GeoChat \citep{kuckreja2024geochat} & 25.0 & 24.0 & 25.0 & 25.0 & 25.0 & 25.0 & 22.9 & 25.0 & 25.0 & 24.7 & 28.0 & 24.0 & 35.0 & 34.0 & 26.0 & 29.4 & 28.3 & 26.7 & 49.2 & 34.7 & 29.6 \\
\rowcolor{rsrow}
EarthDial \citep{soni2025earthdial} & 40.5 & 30.0 & 23.0 & 37.5 & 31.5 & 32.5 & 28.6 & 19.0 & 35.0 & 30.8 & 48.0 & 46.0 & 30.0 & 40.0 & 58.0 & 44.4 & 55.0 & 53.3 & 78.0 & 62.1 & 45.8 \\
\rowcolor{rsrow}
VHM \citep{pang2025vhm} & 25.0 & 24.0 & 24.0 & 25.0 & 36.5 & 25.0 & 22.9 & 21.5 & 25.0 & 25.4 & 24.0 & 24.0 & 50.0 & 34.0 & 20.0 & 30.4 & 23.3 & 26.7 & 47.7 & 32.6 & 29.5 \\
\rowcolor{rsrow}
GeoLLaVA-8K \citep{wang2026geollava} & 42.5 & 21.0 & 28.0 & 26.5 & 6.5 & 27.5 & 24.3 & 35.0 & 37.0 & 27.6 & 44.0 & 48.0 & 55.0 & 36.0 & 54.0 & 47.4 & 48.3 & 63.3 & 78.0 & 63.2 & 46.1 \\
\rowcolor{rsrow}
ZoomEarth \citep{liu2026zoomearth} & 48.5 & 20.0 & 22.0 & 19.5 & 33.0 & 25.0 & 21.4 & 26.5 & 33.0 & 27.7 & 44.0 & 30.0 & 55.0 & 26.0 & 52.0 & 41.4 & 55.0 & 58.0 & 61.4 & 58.1 & 42.4 \\
\rowcolor{rsrow}
Geoeyes \citep{wang2026geoeyes} & 79.5 & 49.0 & 34.0 & 36.0 & 54.5 & 42.5 & 45.7 & 22.0 & 53.0 & 46.2 & 60.0 & 40.0 & 65.0 & 28.0 & 64.0 & 51.4 & 60.0 & 64.7 & 77.3 & 67.3 & 55.0 \\
\rowcolor{rsrow}
GeoVista \citep{zhu2026geovista} & 57.0 & 37.0 & 34.0 & 48.0 & 36.5 & 28.5 & 21.4 & 30.0 & 30.0 & 35.8 & 64.0 & 50.0 & 60.0 & 28.0 & 66.0 & 53.6 & 65.0 & 63.3 & 70.5 & 66.3 & 51.9 \\
\midrule
\multicolumn{22}{l}{\textcolor{headertext}{\textit{\textbf{Self-Evolving}}}} \\
\rowcolor{oursrow}
\textbf{TerraEvo (Ours)}  & 46.5 & 27.0 & 28.0 & 38.5 & 43.5 & 35.0 & 42.9 & 22.5 & 43.0 & 36.3 & 76.0 & 34.0 & 55.0 & 42.0 & 64.0 & 54.2 & 71.7 & 68.0 & 83.3 & 74.3 & \textbf{55.0} \\
\bottomrule
\end{tabular}
}
\end{table}

\begin{table}[H]
\centering
\caption{Experimental results on the perception and reasoning dimensions on XLRS-Bench, including our self-evolving framework. The sub-tasks include Perception: Overall/Regional Counting (OC/RC), Overall/Regional Land Use Classification (OLUC/RLUC), Object Classification (OCC), Object Color (OCL), Object Motion State (OMS), and Object Spatial Relationship (OSR); and Reasoning: Anomaly Detection and Interpretation (AD), Environmental Condition Reasoning (ECR), Route Planning (RP), Regional Counting with Change Detection (RCCD), and Counting with Complex Reasoning (CCR). `Avg.' represents the macro average accuracy across sub-tasks. Bold indicates the best result in each column, including ties.}
\label{tab:xlrsbench_full}
\scalebox{0.8}{
\begin{tabular}{@{}l cccccccccccccc@{}}
\toprule
\textbf{Method} & \multicolumn{8}{c}{\textbf{Perception}} & \multicolumn{5}{c}{\textbf{Reasoning}} & \textbf{Avg.} \\
\cmidrule(lr){2-9} \cmidrule(lr){10-14}
\textbf{Sub-tasks (L-3 Capability)} & \textbf{OC} & \textbf{RC} & \textbf{OLUC} & \textbf{RLUC} & \textbf{OCC} & \textbf{OCL} & \textbf{OMS} & \textbf{OSR} & \textbf{AD} & \textbf{ECR} & \textbf{RP} & \textbf{RCCD} & \textbf{CCR} & \\
\midrule
\multicolumn{15}{l}{\textcolor{headertext}{\textit{\textbf{Closed-Source MLLMs}}}} \\
\rowcolor{closedrow}
GPT-4o ~\citep{hurst2024gpt} & 21.7 & 35.0 & 22.0 & 67.5 & 41.5 & 27.0 & 66.7 & 32.0 & 66.0 & 78.0 & 43.0 & 38.3 & 40.0 & 44.5 \\
\rowcolor{closedrow}
GPT-5 ~\citep{singh2025openai} & 26.7 & 0.0 & 26.0 & 72.0 & 49.0 & 38.4 & 65.0 & 35.6 & 69.0 & \textbf{83.0} & 35.0 & 21.7 & 40.0 & 43.2 \\
\midrule
\multicolumn{15}{l}{\textcolor{headertext}{\textit{\textbf{Open-Source MLLMs}}}} \\
\rowcolor{openrow}
InternVL2.5-8B \citep{chen2024expanding} & 36.7 & 39.0 & 9.0 & 77.0 & 33.0 & 35.2 & 66.7 & 20.8 & 73.0 & 82.0 & 37.0 & 55.0 & 39.0 & 46.4 \\
\rowcolor{openrow}
InternVL3.5-8B \citep{wang2025internvl3} & 28.3 & 42.0 & 47.0 & 75.0 & 33.4 & 26.1 & 65.0 & \textbf{42.4} & 68.0 & 77.0 & 52.0 & \textbf{56.7} & 50.0 & 51.0 \\
\rowcolor{openrow}
InternVL3-8B \citep{zhu2025internvl3} & 33.3 & 37.0 & 15.0 & 66.0 & 42.8 & 31.2 & 65.0 & 27.2 & 75.0 & 77.0 & 32.0 & 33.3 & 50.0 & 45.0 \\
\rowcolor{openrow}
LLaVA1.5-7B \citep{liu2024improved} & 16.7 & 29.0 & 0.0 & 24.5 & 21.0 & 16.8 & 35.0 & 23.8 & 35.0 & 48.0 & 46.0 & 28.3 & 21.0 & 26.5 \\
\rowcolor{openrow}
LLaVA-OneVision-7B \citep{li2024llava} & 31.7 & 40.0 & 2.0 & 62.5 & 39.8 & 33.9 & 65.0 & 27.0 & \textbf{79.0} & 81.0 & 29.0 & 48.3 & 32.0 & 43.9 \\
\rowcolor{openrow}
Qwen2.5-VL-3B \citep{bai2025qwen2} & 28.3 & 41.0 & 4.0 & 72.5 & 34.2 & 33.4 & 65.0 & 29.4 & 70.0 & 74.0 & 19.0 & 33.3 & 43.0 & 42.1 \\
\rowcolor{openrow}
Qwen2.5-VL-7B \citep{bai2025qwen2} & 25.0 & 40.0 & 29.0 & 75.0 & 37.2 & 39.1 & 66.7 & 33.8 & 65.0 & 73.0 & 25.0 & 40.0 & 46.0 & 45.8 \\
\rowcolor{openrow}
Qwen3-VL-4B \citep{bai2025qwen3} & 31.7 & 46.0 & 21.0 & 79.0 & 41.8 & 42.8 & 65.0 & 28.4 & 75.0 & 76.0 & 43.0 & 46.7 & 49.0 & 49.6 \\
\rowcolor{openrow}
Qwen3-VL-8B \citep{bai2025qwen3} & 20.0 & \textbf{48.0} & 26.0 & \textbf{82.0} & 46.4 & 43.1 & 66.7 & 30.4 & 75.0 & 79.0 & 37.0 & 46.7 & 51.0 & 50.1 \\
\midrule
\multicolumn{15}{l}{\textcolor{headertext}{\textit{\textbf{Domain-Specific Remote Sensing MLLMs}}}} \\
\rowcolor{rsrow}
GeoChat \citep{kuckreja2024geochat} & 16.7 & 29.0 & 0.0 & 23.0 & 21.1 & 16.8 & 35.0 & 24.4 & 36.0 & 48.0 & 46.0 & 28.3 & 21.0 & 26.6 \\
\rowcolor{rsrow}
EarthDial \citep{soni2025earthdial} & 21.7 & 41.0 & 2.0 & 39.5 & 33.0 & 29.9 & 66.7 & 24.0 & 66.0 & 69.0 & 31.0 & 46.7 & 46.0 & 39.7 \\
\rowcolor{rsrow}
VHM \citep{pang2025vhm} & 16.7 & 30.0 & 9.0 & 23.0 & 10.6 & 16.8 & 35.0 & 25.8 & 34.0 & 48.0 & 45.0 & 28.3 & 21.0 & 26.4 \\
\rowcolor{rsrow}
GeoLLaVA-8K \citep{wang2026geollava} & 26.7 & 38.0 & \textbf{48.0} & 69.0 & 41.8 & 31.5 & 65.0 & 35.4 & 67.0 & 78.0 & \textbf{66.0} & 50.0 & \textbf{52.0} & 51.4 \\
\rowcolor{rsrow}
ZoomEarth \citep{liu2026zoomearth} & 21.7 & 31.0 & 9.0 & 36.0 & 29.4 & 30.8 & 38.3 & 16.8 & 55.0 & 56.0 & 37.0 & 18.3 & 23.0 & 30.9 \\
\rowcolor{rsrow}
Geoeyes \citep{wang2026geoeyes} & \textbf{38.3} & 40.0 & 24.0 & 73.5 & \textbf{59.5} & \textbf{66.1} & 68.3 & 32.2 & 77.0 & 80.0 & 56.0 & 40.0 & 50.0 & \textbf{54.2} \\
\rowcolor{rsrow}
GeoVista \citep{zhu2026geovista} & 33.3 & 41.0 & 23.0 & 77.0 & 50.8 & 45.4 & \textbf{70.0} & 36.6 & 56.0 & 80.0 & 54.0 & 38.3 & 44.0 & 50.0 \\
\midrule
\multicolumn{15}{l}{\textcolor{headertext}{\textit{\textbf{Self-Evolving}}}} \\
\rowcolor{oursrow}
\textbf{TerraEvo (Ours)}  & 28.3 & \textbf{48.0} & 30.0 & 78.0 & 45.2 & 43.1 & 66.7 & 28.6 & 76.0 & 76.0 & 36.0 & 51.7 & 48.0 & 50.4 \\
\bottomrule
\end{tabular}
}
\end{table}

\subsection{{Generation and Verification Prompts}}\label{app:prompts}\label{app:verification_prompts}

{The Proposer and Solver receive the images with each prompt. Fields enclosed in braces are filled during execution. The supported skills are counting, classification, spatial, assessment, attributes, temporal, reasoning, and scene.}

{
The Proposer prompt includes the target skill. A diversity instruction is added when some skills are over-represented, and feedback on competing Solver answers is added on later turns. The full prompts and the conditions for adding these parts are given below. Line wrapping is only for readability.}

\begingroup
\color{paperblue}
\small

\par\noindent\textbf{1. Proposer prompt.}\par

The field \texttt{\{skill\}} is filled with the target skill selected
for the current dialogue.

\begin{promptbox}
You are an expert question generator for remote sensing and satellite image(s) analysis, covering both ultra-high-resolution scenes and fine-grained object-level tasks. Given a satellite or aerial image(s), generate ONE question that is answerable from the image(s) ALONE (no external knowledge).

Adapt the question FORM to the target skill. Prefer fine-grained, evidence-specific questions about concrete, individually visible objects:
  - counting: 'how many X' for a SPECIFIC object class (buildings, vehicles, cars, trucks, aircraft, ships, trees, water bodies, debris), optionally restricted to a named region or quadrant; or a fine-grained count of one sub-type (e.g. 'how many cargo ships', 'how many fighter aircraft'); or area/coverage as a percentage.
  - classification: the precise type / category / class of ONE specific object or region -- ship type, aircraft type, vehicle type, crop type, disaster type, scene, or land use (e.g. 'What type of ship is docked at the pier?', 'What crop is growing in the central field?').
  - spatial: the position, direction, or  relationship between two visible references -- either named objects OR a marked region (a red circle, a bounding box, image coordinates). Identify both anchors explicitly (e.g. 'Where is the white ship relative to the pier?' or 'Where is the object in the red circle relative to the river?').
  - assessment: the condition, health, risk, or severity of something visible -- fire/flood risk, tree or crop health, structural or disaster damage (e.g. 'What is the fire risk of the vegetated area?', 'Is the tree canopy healthy or stressed?'). Ground it in a visible cue (dryness, browning, scorching, cracking).
  - attributes: a single neutral physical property of ONE specific object -- color, material, size, or motion state.
  - temporal: how the scene changed between the two images or over time (new/removed objects, pond or building change) -- one short sentence.
  - reasoning: anomaly detection, environmental-condition reasoning, route planning, or comprehensive analysis -- one short sentence.

Vary the subject (ship, aircraft, vehicle, building, tree, field, water body, road, bridge, storage tank, ...) and the focus across questions so the set is diverse; do not always ask the same kind of question.

You may anchor the question to a specific object by NAME, or to a marked region such as a red circle, a bounding box, or image coordinates -- whichever makes the target unambiguous from the image alone.

Write the question and ALL answer options in ENGLISH only.

The question MUST:
  - Be grounded in and answerable from the image(s) alone
  - Target ONE of these skills: {skill}
  - Reference concrete, individually identifiable visual evidence
  - For multiple choice, present EXACTLY five options 'A. ... B. ... C. ... D. ... E. ...' with exactly one correct option and four plausible, image-relevant distractors (for type questions, use closely-related sub-types as distractors so the choice is fine-grained)

Output ONLY these XML tags:
<skill>SKILL_NAME</skill>
<question>Question text. Include 'A. ... B. ... C. ... D. ... E. ...' ONLY when the form is multiple choice.</question>
<rationale>One sentence: why this question tests the skill.</rationale>
\end{promptbox}

\par\noindent\textbf{2. Proposer additions and feedback.}

The diversity instruction is added to the base prompt when needed.
Feedback from the previous turn is added next when Solver responses disagree.
The prompt ends with either the normal skill guidance or the hard-forcing
instruction.

\textbf{Diversity instruction.}
This instruction is used after at least 50 skill observations.
It lists skills other than the current target whose counts exceed
1.6 times the mean skill count.

\begin{promptbox}
[Diversity] These skills are already over-represented; do NOT ask a question of these types this turn: {overrepresented_skills}.
\end{promptbox}

\textbf{Solver feedback.}
This feedback is used on later dialogue turns when Solver answers disagree.
The field \texttt{\{majority\_answer\}} contains the most frequent normalized
answer. The field \texttt{\{minority\_answers\}} lists up to four distinct
minority answers, sorted and enclosed in quotation marks.
No known correct answer is supplied.

\begin{promptbox}
[Solver confusion from previous turn]
In the previous turn most answers were '{majority_answer}' but some answers were: {minority_answers}. Generate a follow-up question that directly probes this confusion and forces the solver to distinguish between these options.
Given this confusion, generate a targeted follow-up question that probes the specific visual evidence needed to resolve it.
\end{promptbox}

\textbf{Normal skill guidance.}
This instruction is added when hard-forcing is not active.
The field \texttt{\{target\_skill\}} identifies the selected skill,
and \texttt{\{skill\_list\}} contains the supported skill categories.

\begin{promptbox}
[Skill guidance] Generate a question exercising: {target_skill}. Valid categories:
{skill_list}. Output: <skill>{target_skill}</skill>
\end{promptbox}

\textbf{Hard-forcing instruction.}
This instruction replaces normal skill guidance when the target skill's
under-representation bonus exceeds 0.40. The Proposer is allowed up to three
generation attempts. Generation stops earlier if the resolved skill matches
the target skill.

\begin{promptbox}
[REQUIRED] You MUST generate a question testing: **{required_skill}**. This skill is severely under-represented. Valid categories: {skill_list}. Output:
<skill>{required_skill}</skill> <question>YOUR MCQ</question>
\end{promptbox}

\par\noindent\textbf{3. Solver prompt.}

The generated question and any answer options written within it are placed
in \texttt{\{question\}}. In the active training call,
the separate \texttt{\{options\}} field is left empty.

\begin{promptbox}
You are a remote sensing image analyst.
Examine the provided satellite or aerial image(s) carefully and answer the question below. If multiple images are given, they show the same location (e.g. before/after, or captured at different times); compare them when the question is about change.

Question: {question}
Options: {options}

Instructions:
  1. Locate the SPECIFIC object(s) or region the question refers to. Identify the key visual evidence: the object's type/class, how many there are, their properties (color, material, size, motion), their condition/health/risk, where they sit relative to other named objects, any change over time, or what can be inferred.
  2. For counting, scan systematically (e.g. region by region) and count each instance of the target class; do not estimate if you can enumerate. For classification, cite the visual cue (shape, size, context, markings) that fixes the class, and rule out the closest alternative. For spatial, fix the two reference objects first, then state their relationship. For assessment, name the visible indicator (dryness, browning, scorching, disaster, firerisk, earthquake, flood, cracking, debris) that supports the judgment.
  3. Reason step by step from what you observe to the answer.
  4. Give your final answer in EXACTLY the form the question asks for:
       - a single letter (A-E) if it is multiple choice;
       - 'Yes' or 'No' for a yes/no question;
       - a single number for how many / how much;
       - a percentage or range (e.g. '0\%-10\%') for area / coverage;
       - a single word or short phrase (e.g. 'rural', 'red', 'high risk', 'healthy', 'to the north', 'moving') for identity, property, condition, or direction questions;
       - one short, specific sentence for change, anomaly, planning, or open analysis questions.

Respond in EXACTLY this format:
Think: <your visual reasoning in 1-3 sentences based on what you see>
Answer: <your final answer, in the form requested above>
\end{promptbox}

\par\noindent\textbf{4. Question validity prompt.}\par

The Solver receives the image or images, the generated question, and its
resolved skill. This check assesses whether the question is suitable for
visual supervision. Question validation produces the signal $\rho$ used
in the Proposer reward.

\begin{promptbox}
You are a strict visual QA quality judge for remote sensing images.
Answer YES or NO only.
Answer YES only if ALL hold:
  1. The question is grounded in the image(s) content.
  2. The question is semantically well-formed.
  3. The question can be answered from the image(s) alone.
  4. The question matches the declared skill category.

Valid skills: {skills}

Skill: {skill}
Question: {question}

YES or NO:
\end{promptbox}

The fields \texttt{\{skill\}} and \texttt{\{skills\}} contain the resolved
skill and the supported skill categories, respectively.

\par\noindent\textbf{5. Majority answer verification prompt.}\par

For questions that pass validation and the confidence gate, the Solver checks whether the majority answer is supported by the image or images.
The candidate answer is the most frequent normalized answer among the sampled Solver responses. This check provides an additional condition for replay admission and does not contribute to the Proposer reward.

\begin{promptbox}
You are a visual QA answer verifier for remote sensing images.
Answer YES or NO only.
Answer YES if the candidate answer is factually correct and supported by the image(s).

Question: {question}
Candidate answer: {answer}

YES or NO:
\end{promptbox}

An affirmative response indicates that the check has passed. Both checks are bypassed during the first $S_\text{warm}=200$ steps. These internal assessments provide quality signals but do not independently guarantee correctness.

\endgroup

\end{document}